\documentclass[letterpaper]{article} 
\usepackage[preprint]{aaai2027}  
\usepackage[hyphens]{url}  
\usepackage{graphicx} 
\usepackage{natbib}  
\usepackage{caption} 
\usepackage{booktabs}

\usepackage{amsmath}
\usepackage{amssymb}
\usepackage[utf8]{inputenc}
\usepackage{microtype}
\usepackage{array}
\usepackage{subcaption}
\usepackage{multirow}
\usepackage{makecell}
\usepackage{xcolor}
\usepackage{listings}
\usepackage{tcolorbox}
\tcbuselibrary{breakable,listings}
\usepackage{enumitem}

\newcommand{\eg}{e.g., }
\newcommand{\ie}{i.e., }

\newcommand{\aka}{a.k.a. }

\newcommand{\figref}[1]{Figure~\ref{#1}}

\newcommand{\ours}{PERA}
\newcommand{\positive}{\emph{positive}}
\newcommand{\negative}{\emph{negative}}
\newcommand{\zero}{\emph{zero-score-change}}

\title{PERA: Polarity-Aware Example Retrieval-Augmented Framework for Peer Review Rebuttal Generation}

\author{
    Hanqing Yu\textsuperscript{\rm 1},
    Zijie Wang\textsuperscript{\rm 1},
    Junjie Huang\textsuperscript{\rm 2}\corresponding,
    Win-Bin Huang\textsuperscript{\rm 1,\rm 3}\corresponding
}
\affiliations{
    \textsuperscript{\rm 1}Department of Information Management, Peking University, Beijing, China\\
    \textsuperscript{\rm 2}College of Computer and Information Science, Southwest University, Chongqing, China\\
    \textsuperscript{\rm 3}Center for Digital Intelligence Science and Education Research, Peking University Chongqing Research Institute of Big Data, Chongqing, China\\
    junejihuang@swu.edu.cn, huangwb@pku.edu.cn
}

\begin{document}
\maketitle
\begin{abstract}
Academic peer review rebuttal generation requires authors to strategically persuade reviewers by leveraging effective argumentation patterns while avoiding ineffective ones.
Existing approaches for academic rebuttal generation largely treat rebuttals as undifferentiated text, resulting in generic and less targeted responses.
We propose PERA, a polarity-aware retrieval-augmented framework that categorizes historical review--rebuttal pairs by rebuttal polarity, defined through post-rebuttal reviewer score changes, and retrieves relevant examples to guide generation.
PERA employs a three-stage pipeline that integrates structural pattern matching, fine-grained semantic search over reviewer concerns, and retrieval-augmented generation.
Experiments across five large language model backbones demonstrate consistent improvements over baselines across automatic, LLM-based, and human evaluations.
Further analyses show that positive-polarity examples contribute most substantially to performance gains, while negative-polarity examples provide complementary guidance by highlighting ineffective rebuttal strategies.
Overall, PERA assists researchers in crafting targeted rebuttals by learning from successful and failed historical cases.
\end{abstract}

\section{Introduction}
Academic peer review rebuttal is a persuasion process under information asymmetry, where authors aim to address reviewers' concerns and improve acceptance prospects \cite{crawford1982strategic}. 
An effective rebuttal must selectively reinforce successful argumentation patterns while avoiding strategies historically associated with unfavorable outcomes. 
This motivates distinguishing between rebuttal strategies correlated with effective versus ineffective outcomes (\aka positive vs negative)~\cite{li2025effective}.
Prior work in contrastive learning highlights the value of leveraging both positive and negative signals to constrain model behavior \cite{khosla2020supervised}. 
Related principles have proven effective in generative modeling, where incorporating both positive and negative prompts improves controllability \cite{liu2022compositional,zhang2023adding,dong2025dreamartist}, and in large language model applications, where counterexamples or ``what-not-to-do'' instructions help reduce errors across reasoning \cite{li2025one}, code generation \cite{chen2025self}, and factual grounding \cite{furumai2024zero}. 
Inspired by these findings, we investigate whether polarity-aware signals (\aka positive or negative) can be operationalized at the retrieval and prompting level for rebuttal generation.

\begin{figure}[t]
\centering
\includegraphics[width=\linewidth]{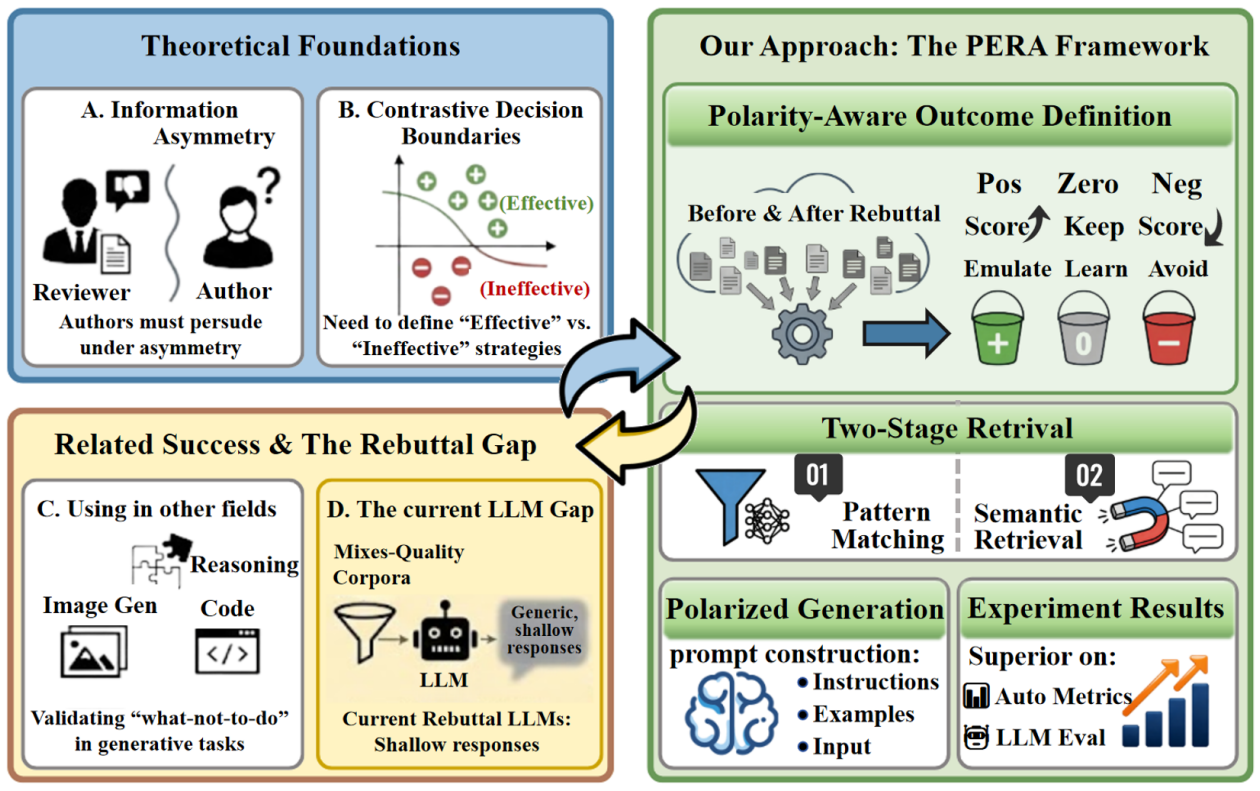}
\caption{From Theory to Practice: Overview of the PERA Framework. Top-left: Theoretical motivation (information asymmetry, contrastive learning). Bottom-left: The rebuttal generation gap and related success in other domains. Right: The \ours{} pipeline (outcome-based polarity definition, two-stage retrieval, polarized prompting) and its validation across multiple independent experiments.}
\label{fig:introduction}
\end{figure}

We instantiate this idea by using post-hoc review score changes as a scalable proxy for rebuttal effectiveness, categorizing rebuttal cases into \positive{} (score-improving), \negative{} (score-lowering), and \zero{} (non-improving) examples. 
Empirical analyses show that rebuttals associated with different score-change outcomes exhibit systematic differences in argumentation and strategy \cite{miyao2019does,huang2023makes,staudinger2024analysis}. 
However, LLM-based academic writing assistants \cite{wang2025scholarcopilot}, often trained on mixed-quality corpora, overlook these distinctions and produce generic, weakly targeted responses.

To address this gap, we propose the PERA framework (Figure~\ref{fig:introduction}), a polarity-aware examples retrieval-augmented generation approach. 
PERA adapts RAG \cite{lewis2020retrieval} by shifting retrieval from purely semantic similarity to outcome-based effectiveness signals derived from review score changes. 
It employs a two-stage retrieval: pattern matching based on review score distributions and semantic search (paper-level and review-level semantic alignment). 
Together with the subsequent polarity-aware prompt construction,
this process forms a three-stage retrieval-augmented pipeline.
Retrieved polarized examples are then structurally integrated into the prompt,
providing both positive guidance and cautionary signals for rebuttal generation.
Experiments across five LLM backbones show that PERA consistently outperforms strong baselines on automatic and LLM-based evaluation metrics. 
Ablation studies further demonstrate that while positive examples drive the primary gains, negative and zero-score examples provide complementary benefits by helping models avoid recurring ineffective rebuttal patterns.

Our contributions are as follows:
\begin{itemize}[leftmargin=*] \item \textbf{Theoretical and Empirical Validation}: We validate that academic rebuttals exhibit outcome-correlated polarity signals and show that effective and ineffective rebuttals are distinguishable from review outcomes under controlled evaluation. This establishes a principled basis for using historical rebuttal outcomes as supervisory signals for reliable and effective RAG systems.

\item \textbf{Methodological Innovation}: We propose the \ours{} framework, which integrates pattern matching, semantic search, and review-level matching in a three-stage polarity-aware retrieval pipeline, enabling the dynamic injection of contextually relevant positive and negative examples.

\item \textbf{Comprehensive Evaluation}: We demonstrate that \ours{} achieves consistent performance gains across diverse LLM architectures through automatic, LLM-based, and human evaluations. Ablation studies further confirm the necessity of each component in the proposed system. \end{itemize}

This extended version includes the full technical appendix (Appendices A--L), covering detailed dataset statistics, evaluation rubrics, additional ablations, hyperparameter sensitivity analyses, and prompt templates.

\section{Related Work}
\label{sec:related_work}

\subsection{Scholar Evaluation}
Peer review hinges on consensus achieved through the ``review-rebuttal'' dialogue, yet lacks a systematic framework for evaluating author rebuttals. Empirical studies identify characteristics of successful rebuttals \cite{huang2023makes}, but existing research diverges into isolated paradigms: outcome-statistical approaches using rating changes \cite{miyao2019does,kargaran2025insights}, argument-structural methods using logical interaction metrics \cite{cheng2020ape,wu2022incorporating}, and socio-rhetorical analyses of communicative impact \cite{huang2023makes,purkayastha2023exploring}. The classic Argument Quality Assessment (AQA) framework provides a theoretical lens for integration \cite{wenzel1990three, wachsmuth2017computational}, but its operationalization for peer-review rebuttals remains largely underdeveloped.
\subsection{LLM Persuasion}
Empirical studies demonstrate that LLM-generated personalized messages outperform generic information across various domains \cite{matz2024potential,salvi2025conversational,karinshak2023working}, notably relying more on logical analysis and factual knowledge compared to human emotional narratives \cite{verma2025reasoning,salvi2025conversational}. Current research integrates RAG to enhance persuasiveness \cite{furumai2024zero}, while developing evaluation frameworks based on multi-agent simulations \cite{bozdag2025persuade} and fine-grained judgments \cite{liang2024debatrix}.
\subsection{LLM for Peer Review}
LLMs enhance peer review through multi-agent collaboration for review generation \cite{d2024marg,jin2024agentreview,wang2020reviewrobot,yuan2022can}, graph-structured representations and multimodal assessments \cite{lu2025agent,wang2020reviewrobot,ghosal2019deepsentipeer}, and empirical analysis of social factors such as reviewer bias \cite{jin2024agentreview,kargaran2025insights}. Large-scale rebuttal dialogue datasets \cite{zhang2025re,dycke2023nlpeer,kang2018dataset} and domain adaptation tools \cite{gao2024reviewer2,yuan2022can} provide foundations for automated review systems. However, existing efforts predominantly focus on review generation and analysis, with less exploration of rebuttal generation in review dialogues.





\section{Polarity-Aware Rebuttal Data}
\label{sec:dataset_analysis}
This section introduces the rebuttal data used in this work and establishes the empirical basis of the proposed polarity-aware retrieval framework.
Rather than presenting a new benchmark, our goal is to construct a large-scale, real-world rebuttal corpus and to validate that outcome-based polarity distinctions reflect meaningful and perceptible differences in overall rebuttal effectiveness.

\subsection{Data Collection}

We construct a large-scale dataset of academic peer review rebuttals by crawling OpenReview.net for ICLR conferences from 2022 to 2025.
The raw data consists of 26,901 submitted papers spanning four conference cycles.
Following prior work~\cite{huang2023makes}, we collect review records at two critical time points: \textbf{T1}, corresponding to the initial review submission, and \textbf{T2}, corresponding to the final decision after the rebuttal phase.

We apply a series of data cleaning procedures to ensure data quality, including the removal of incomplete review--rebuttal pairs and inconsistent score records.
After cleaning, the dataset contains 26,082 papers with 102,397 reviews.
Appendix B.1 details crawling, preprocessing, and the year-wise distribution; Appendix B.2 provides further analysis.

\subsection{Outcome-Based Polarity Definition}
\label{subsec:polarity_aware}

A central concept in this work is \textbf{polarity-aware} example modeling, which categorizes rebuttal cases according to their observed outcome effectiveness.
Specifically, we define three polarity categories based on review score changes between T1 and T2, conditioned on the availability of rebuttals:

\begin{itemize}[leftmargin=*]
\item \textbf{Positive examples} ($\mathcal{E}_{\text{pos}}$): reviews whose scores increase after the rebuttal stage.
\item \textbf{Negative examples} ($\mathcal{E}_{\text{neg}}$): reviews whose scores decrease after the rebuttal stage.
\item \textbf{Zero-score-change examples} ($\mathcal{E}_{\text{zero}}$): reviews whose scores remain unchanged after the rebuttal stage.
\end{itemize}

This tri-polar categorization goes beyond a binary success--failure view by distinguishing rebuttals that actively harm acceptance prospects from those that simply fail to improve reviewer assessments.
Such distinctions are particularly important for retrieval-based learning, where ineffective or counterproductive strategies should be explicitly avoided rather than implicitly treated as neutral.

\begin{table*}[t]
\centering

\begin{tabular}{lcccc}
\toprule
 & \multicolumn{2}{c}{\textbf{Without Metrics-guided}} & \multicolumn{2}{c}{\textbf{With Metrics-guided}} \\
\cmidrule(lr){2-3} \cmidrule(lr){4-5}
\textbf{Model} & \textbf{Random} & \textbf{Ours} & \textbf{Random} & \textbf{Ours} \\
\midrule
GPT-5.2 & 66.67\% & 71.33\% & 68.67\% & 75.33\% \\
DeepSeek V3.2 & 63.33\% & 65.33\% & 66.67\% & 70.00\% \\
\bottomrule
\end{tabular}

\caption{LLM-based distinguishability of polarity-aware rebuttals under different pairing
and evaluation settings.}
\label{tab:llm_judge_results}
\end{table*}
\subsection{Validating Polarity-Aware Boundaries with LLM Judges}
\label{subsec:llm_as_judge_data_validation}

We validate whether these outcome-aligned polarity signals correspond to perceivable differences in rebuttal quality and effectiveness.
Specifically, we investigate whether positive and negative rebuttals form a distinguishable boundary beyond random variation and whether this boundary is sharpened through our structured retrieval.

\paragraph{Validation Setup.} We evaluate two pairing methods: \textbf{Random}, which pairs \positive{} examples with \negative{} or \zero{} examples arbitrarily, and \textbf{Ours}, which uses retrieval-based matching (see Methodology) to pair examples with similar review patterns and semantic content.

GPT-5.2 and DeepSeek V3.2 judge which rebuttal in a pair better addresses the reviewer's concerns. We test free-form and metrics-guided settings; Appendix B.3 provides full details.

\paragraph{Findings and Implications.} Results in Table~\ref{tab:llm_judge_results} indicate that LLM judges consistently identify positive rebuttals at rates exceeding random guessing. This confirms that score-based polarity reflects a meaningful effectiveness boundary rather than statistical noise.

Crucially, this boundary becomes more pronounced under our retrieval strategy. By controlling for review context, our method reduces confounders and allows judges to more reliably distinguish quality. Furthermore, metric-guided evaluation further improves performance, suggesting that explicit criteria surface subtle but systematic differences. These findings confirm that polarity-aware signals are structured and exploitable, justifying the design of \ours{} in providing both positive guidance and cautionary signals for rebuttal assistance. Such a polarity-aware framework enables the model to not only emulate effective strategies but also explicitly avoid the specific pitfalls that lead to negative outcomes.

\section{Methodology}
\label{sec:method}

\begin{figure*}[t]
\centering
\includegraphics[width=0.9\textwidth]{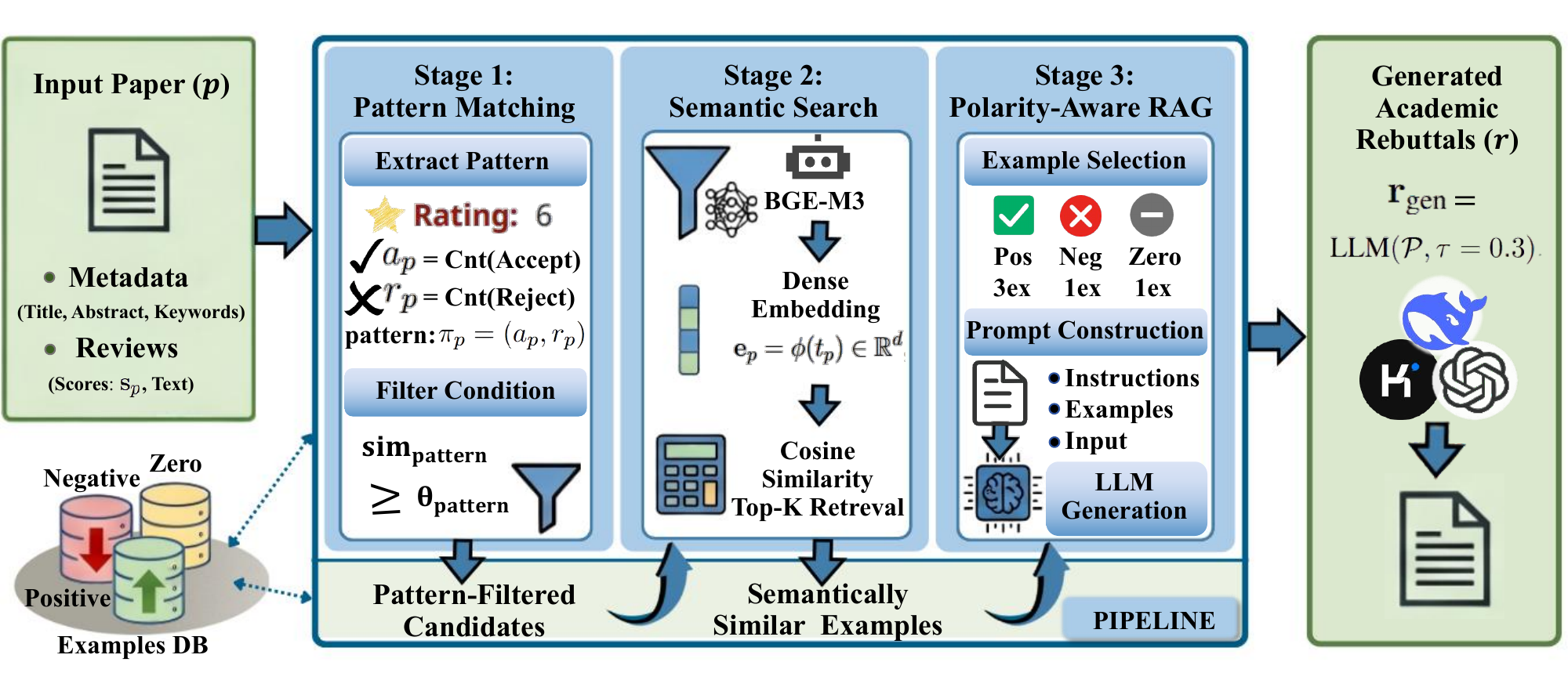}
    \caption{Overview of \ours{} for rebuttal generation. \ours{} organizes rebuttal generation as a three-stage retrieval-augmented pipeline: (1) Pattern Matching filters papers with matched review score distributions to ensure polarity alignment, (2) Semantic Search retrieves topically similar papers using embedding-based similarity under the polarity constraint, and (3) Polarity-aware Retrieval-Augmented Generation constructs a structured prompt from retrieved \positive, \negative, and \zero{} examples to guide the language model in generating rebuttals.}
    \label{fig:architecture}
\end{figure*}

In this section, we propose \textbf{\ours} (Polarity-aware Example Retrieval for Rebuttal Generation), a retrieval-augmented framework that generates academic rebuttals by constructing polarity-aware examples (\ie \positive, \negative, and \zero).
\figref{fig:architecture} illustrates the overall architecture of the \ours{} framework.

\subsection{Pattern Matching}
The first stage of \ours{} performs pattern matching to filter candidate papers based on their review score distribution.
The key intuition is that papers with similar acceptance--rejection ratios are evaluated under comparable review settings, making their rebuttal strategies more transferable.
For instance, rebuttal strategies in an all-positive setting (where reviewers mainly request clarifications or minor revisions) differ substantially from those in an all-negative setting, where rebuttals must focus on defending core contributions and addressing concerns fundamental to the review.

Given an input paper $p$ with $n_p$ reviews $\mathbf{s}_p = [s_1, \ldots, s_{n_p}]$, we represent its review pattern as $\pi_p = (a_p, r_p)$, where
\begin{equation}
a_p = \sum_{i=1}^{n_p} \mathbb{I}[s_i \geq \tau], \quad r_p = n_p - a_p,
\end{equation}
and $\tau = 6$ is the acceptance threshold.

For a candidate paper $q$ with pattern $\pi_q = (a_q, r_q)$, we define pattern similarity as
\begin{equation}
\text{sim}_{\text{pattern}}(\pi_p, \pi_q)=
\begin{cases}
1 - \frac{|a_p - a_q|}{n_p}, & \text{if } n_p = n_q,\\
1 - \left|\frac{a_p}{n_p} - \frac{a_q}{n_q}\right|, & \text{otherwise}.
\end{cases}
\end{equation}

This formulation prioritizes exact configuration matching when available, and falls back to ratio-based matching under data sparsity.
For example, a paper with a $2$-accept/$2$-reject pattern is first matched with other $2$-$2$ papers; if insufficient candidates exist, papers with similar acceptance ratios such as $1$-$1$ are considered.
We retain candidates with $\text{sim}_{\text{pattern}} \geq \theta_{\text{pattern}}$, and apply this procedure independently to the \positive, \negative, and \zero{} example pools.

While we instantiate pattern matching using numerical review scores from OpenReview, 
the underlying principle does not rely on a specific scoring scale.
More generally, pattern matching applies to any review setting where coarse acceptance signals
or reviewer stance indicators can be inferred from the review context.

\subsection{Semantic Search}

After accept--reject pattern matching, \ours{} performs a two-stage semantic search to identify topically relevant rebuttal cases.
This stage first retrieves semantically similar \emph{papers}, and then refines relevance by matching \emph{reviews}, enabling fine-grained alignment with reviewer concerns.

\paragraph{Paper-level Semantic Search.}
For each paper, we construct a semantic representation by concatenating its title, keywords, and abstract into a single text sequence
$t = \text{title} \oplus \text{keywords} \oplus \text{abstract}$.
We encode this text using a pre-trained embedding model $\phi$ to obtain a dense vector representation:
\begin{equation}
\mathbf{e}_p = \phi(t_p) \in \mathbb{R}^d,
\end{equation}
where $d = 1024$.
In our implementation, we use the BGE-M3 model~\cite{chen2024bge} to generate semantic embeddings.

Given the input paper embedding $\mathbf{e}_p$ and the pattern-matched candidate set $\mathcal{C}$, we compute semantic similarity using cosine similarity:
\begin{equation}
\text{sim}_{\text{semantic}}(\mathbf{e}_p, \mathbf{e}_q) =
\frac{\mathbf{e}_p \cdot \mathbf{e}_q}{\|\mathbf{e}_p\| \|\mathbf{e}_q\|}.
\end{equation}

We retrieve the top-$K_p$ most similar papers from each example pool (\emph{positive}, \emph{negative}, and \emph{zero-score-change}), where $K_p = 100$ in our experiments, yielding candidate sets $\mathcal{C}_{\text{pos}}$, $\mathcal{C}_{\text{neg}}$, and $\mathcal{C}_{\text{zero}}$.
Notably, semantic search is performed \emph{after} accept--reject pattern matching, ensuring that topically similar but pattern-mismatched papers are excluded.

\paragraph{Review-level Semantic Search.}
After retrieving semantically similar papers, \ours{} further refines relevance by matching individual reviewer concerns at the review level to obtain examples for generation.
For each review $r$ of the input paper, we generate an embedding $\mathbf{e}_r$ from the reviewer-stated weaknesses and questions when available, or from the full review text otherwise.
We then retrieve the top-$K_r$ most similar reviews from the candidate papers, where $K_r = 5$.

This review-level matching enables \ours{} to align rebuttal examples with the specific weaknesses raised by reviewers.
For example, if a reviewer questions the novelty of the submission, \ours{} prioritizes examples where similar novelty-related concerns were raised, along with rebuttals that explicitly addressed such critiques.
By contrast, examples addressing orthogonal issues (\eg experimental design or clarity) are deprioritized even when topically similar.

This two-stage semantic search strategy allows \ours{} to first align papers at a coarse topical level and then select rebuttal examples that address the concerns of each reviewer.

\subsection{Retrieval-Augmented Generation}

The final stage of \ours{} leverages the retrieved, polarity-aware examples to guide rebuttal generation.
Unlike generic few-shot prompting, \ours{} explicitly structures examples according to their observed score-change polarity, providing both positive guidance and cautionary signals.

\subsubsection{Polarity-Aware Example Integration}

Given a target review $r$, \ours{} organizes the retrieved cases into three polarity-specific sets:
positive examples $\mathcal{E}_{\text{pos}}$, negative examples $\mathcal{E}_{\text{neg}}$, and zero-score-change examples $\mathcal{E}_{\text{zero}}$.
The construction and selection criteria of these sets follow the outcome-based polarity definition above.

Each example preserves the paper metadata, associated rebuttal, and original review fields, including ``Weaknesses'' and ``Questions'' when available.

\subsubsection{Prompt Construction}

The generation prompt $\mathcal{P}$ is formed by concatenating the instruction, polarity-aware examples, and the target input:
\begin{equation}
\mathcal{P} = \mathcal{I}_{\text{instruction}} \oplus
\mathcal{E}_{\text{pos}} \oplus
\mathcal{E}_{\text{neg}} \oplus
\mathcal{E}_{\text{zero}} \oplus
\mathcal{P}_{\text{input}}.
\end{equation}

The instruction $\mathcal{I}_{\text{instruction}}$ explicitly encourages the model to emulate effective rebuttal strategies from positive examples, recognize common pitfalls illustrated by negative examples, and avoid ineffective patterns observed in zero-score-change cases.
The input component $\mathcal{P}_{\text{input}}$ contains the target paper and its associated reviews.

\subsubsection{Rebuttal Generation}

Rebuttals are generated using a large language model $M$ with temperature $\tau = 0.3$:
\begin{equation}
\mathbf{r}_{\text{gen}} = \text{LLM}(\mathcal{P}, \tau = 0.3).
\end{equation}

By exposing the language model to polarity-aware exemplars,
this stage operationalizes the retrieved signals in a concrete downstream task.
We emphasize that rebuttal generation here serves as an instantiation of the proposed
polarity-aware retrieval framework rather than the central contribution of the framework.

\section{Experiments}
\label{sec:experiments}

We conduct comprehensive experiments to evaluate the effectiveness of \ours{} and address the following four research questions concerning effectiveness:
\begin{itemize}[leftmargin=*]
    \item \textbf{RQ1:} Does \ours{} outperform baseline methods in generating high-quality rebuttals across different LLM backbones and conference venues?
    
    \item \textbf{RQ2:} What is the contribution of each component (positive, negative, and zero examples) in \ours's retrieval mechanism?
    
    \item \textbf{RQ3:} (Studied in Appendix E) How sensitive is \ours{} to different hyperparameter settings, and what are the optimal configurations?
    
    \item \textbf{RQ4:} (Studied in Appendix I) What are the qualitative characteristics of rebuttals generated by \ours{} compared to baseline methods?
\end{itemize}

\subsection{Experimental Setup}
\label{subsec:experimental_setup}

\subsubsection{Dataset and Data Partitioning}

From the \positive{} pool, we randomly select 10\% to serve as the test set. The remaining 90\% of \positive{} are combined with all \negative{} and \zero{} to form the knowledge retrieval database. This partitioning strategy ensures that test cases do not appear in the knowledge base, preventing data leakage and providing a realistic evaluation scenario. The final test set contains 1,824 samples after filtering for valid reviews.

\subsubsection{Evaluation Metrics}

We employ multiple evaluation metrics to comprehensively assess rebuttal quality:

\begin{itemize}[leftmargin=*]
    \item \textbf{Automatic Metrics}: We use BLEU~\cite{papineni2002bleu}, ROUGE-2 and ROUGE-L~\cite{lin2004rouge}, and BERTScore~\cite{zhang2019bertscore} to measure n-gram overlap and semantic similarity between generated rebuttals and their corresponding references.
    
    \item \textbf{LLM Evaluation Metrics}: Following the evaluation framework proposed in Appendix A, we assess five dimensions: \textit{Response Completeness}, \textit{Logical Rebuttal Strength}, \textit{Evidence Validity}, \textit{Academic Dialogue Appropriateness}, and \textit{Balance between Disciplinary Consensus and Innovation}. Each dimension is rated on a 10-point scale, with higher scores indicating better quality.

    \item \textbf{Human Evaluation Metrics}: We further conduct triple-annotator human evaluation on the same 1,824 test items. For each item, annotators (1) select an overall preference label among \textit{real}, \textit{PERA}, and \textit{baseline}, and (2) score all three responses on the five criteria defined in Appendix A using a unified 10-point Likert scale.
\end{itemize}   

\subsubsection{LLM Backbones}

We evaluate five LLM backbones to assess robustness and generalizability across model families and access regimes, including both closed-source and open-source deployment systems.

Closed-source models include GPT-4.1 and Gemini 2.5 Flash, representing state-of-the-art proprietary systems typical of academic writing assistance. Open-source models include Kimi K2, DeepSeek-V3, and DeepSeek-R1. Each baseline uses the same LLM backbone.

\subsection{RQ1: Overall Performance Evaluation}
\label{subsec:rq1_overall_performance}

To answer RQ1, we compare PERA against baseline across multiple LLM backbones and four evaluation settings: automatic, LLM-based, human, and cross-conference evaluations.

\begin{table*}[t]
\centering
\small
\begin{tabular}{lcccc}
\toprule
\textbf{Method} & \textbf{BLEU $\uparrow$} & \textbf{ROUGE-2 $\uparrow$} & \textbf{ROUGE-L $\uparrow$} & \textbf{BERTScore $\uparrow$} \\
\midrule
\multicolumn{5}{l}{\textit{Closed-source Models}} \\
\midrule
GPT-4.1 (Baseline) & 0.0252 & 0.0880 & 0.1466 & 0.8610 \\
GPT-4.1 (PERA) & \textbf{0.0445} & \textbf{0.1108} & \textbf{0.1555} & 0.8610 \\
 & +76.16\%$^{***}$ & +25.88\%$^{***}$ & +6.07\%$^{***}$ & +0.00\% \\
\midrule
Gemini 2.5 Flash (Baseline) & 0.0648 & 0.1376 & 0.1693 & 0.8609 \\
Gemini 2.5 Flash (PERA) & \textbf{0.0693} & \textbf{0.1393} & \textbf{0.1774} & \textbf{0.8630} \\
 & +6.92\%$^{**}$ & +1.20\% & +4.54\%$^{***}$ & +0.24\%$^{***}$ \\
\midrule
\multicolumn{5}{l}{\textit{Open-source Models}} \\
\midrule
Kimi K2 (Baseline) & 0.0117 & 0.0627 & 0.1279 & 0.8531 \\
Kimi K2 (PERA) & \textbf{0.0273} & \textbf{0.0843} & \textbf{0.1444} & \textbf{0.8538} \\
 & +132.84\%$^{***}$ & +34.42\%$^{***}$ & +12.94\%$^{***}$ & +0.08\%$^{**}$ \\
\midrule
DeepSeek-V3 (Baseline) & 0.0122 & 0.0656 & 0.1228 & 0.8538 \\
DeepSeek-V3 (PERA) & \textbf{0.0214} & \textbf{0.0746} & \textbf{0.1316} & \textbf{0.8559} \\
 & +74.88\%$^{***}$ & +13.68\%$^{***}$ & +7.16\%$^{***}$ & +0.25\%$^{***}$ \\
\midrule
DeepSeek-R1 (Baseline) & 0.0116 & 0.0526 & 0.1118 & 0.8471 \\
DeepSeek-R1 (PERA) & \textbf{0.0161} & \textbf{0.0540} & \textbf{0.1159} & \textbf{0.8474} \\
 & +39.28\%$^{***}$ & +2.66\%$^{**}$ & +3.67\%$^{***}$ & +0.04\% \\
\bottomrule
\end{tabular}%

\caption{Main experimental results comparing \ours{} against baseline across different LLM backbones. Bold numbers indicate better performance. Statistical significance: $^{***}$ p $< 0.001$, $^{**}$ p $< 0.01$, $^{*}$ p $< 0.05$.}
\label{tab:main_results}
\end{table*}
\paragraph{Results on Automatic Metrics.} Table~\ref{tab:main_results} presents the main experimental results comparing PERA against the baseline across all LLM backbones. PERA demonstrates significant improvements across automatic metrics. The most substantial gains are observed in BLEU scores, with improvements ranging from 39.28\% to 132.84\%. ROUGE-2 scores show moderate but consistent improvements (1.20\% to 34.42\%), while ROUGE-L and BERTScore exhibit smaller but still positive gains. These results indicate that our retrieval mechanism successfully guides LLMs to generate rebuttals that are more lexically and semantically similar to high-quality reference examples. To control for prompt-engineering effects, we additionally compare against a stronger fixed-exemplar baseline in Appendix D.
\paragraph{Cross-Conference Generalization (NeurIPS-500).} To test transferability beyond ICLR, we additionally evaluate on 500 NeurIPS 2025 paper instances. Table~\ref{tab:nips500_main} shows that PERA consistently outperforms baseline on both tested backbones (GPT-4.1 and DeepSeek-V3). The largest gains remain on BLEU and ROUGE-2, while ROUGE-L and BERTScore also improve. Although absolute scores are slightly lower than the ICLR-centered setting, the relative improvements remain strong, indicating robust cross-venue generalization. See Appendix C for complete setup and empirical analysis details.

\begin{table*}[t]
\centering
\small
\setlength{\tabcolsep}{3.5pt}

\begin{tabular}{lcccc}
\toprule
\textbf{Method} & \textbf{BLEU} & \textbf{ROUGE-2} & \textbf{ROUGE-L} & \textbf{BERTScore} \\
\midrule
GPT-4.1 (Base) & 0.0238 & 0.0846 & 0.1442 & 0.8598 \\
GPT-4.1 (PERA) & \textbf{0.0389} & \textbf{0.1027} & \textbf{0.1510} & \textbf{0.8603} \\
Improvement & +63.45\%$^{***}$ & +21.39\%$^{***}$ & +4.72\%$^{**}$ & +0.06\% \\
\midrule
DeepSeek-V3 (Base) & 0.0114 & 0.0618 & 0.1201 & 0.8526 \\
DeepSeek-V3 (PERA) & \textbf{0.0189} & \textbf{0.0701} & \textbf{0.1278} & \textbf{0.8540} \\
Improvement & +65.79\%$^{***}$ & +13.43\%$^{**}$ & +6.41\%$^{***}$ & +0.16\%$^{*}$ \\
\bottomrule
\end{tabular}

\caption{Cross-conference automatic-metric results on 500 NeurIPS 2025 paper instances.}
\label{tab:nips500_main}
\end{table*}
\paragraph{Results on LLM-based Evaluation.} To further validate the quality of generated rebuttals, we employ LLM-based evaluation using GPT-5.2 and DeepSeek V3.2 as judges. The judges assess rebuttals generated by PERA or baseline across the five dimensions defined in Appendix A. Table~\ref{tab:llm_judge_eval} presents the judge evaluation results, showing consistent improvements across all five dimensions.
\paragraph{Results on Human Evaluation.} Table~\ref{tab:human_eval_full_scores} reports the mean human-evaluation scores from three independent annotators on 1,824 test items across the five criteria. PERA substantially outperforms \textit{baseline} on all dimensions and is close to, or better than, \textit{real} on most dimensions. Detailed preference distributions and additional human-evaluation results are provided in Appendix H. Overall, these findings indicate that PERA is clearly stronger than baseline and competitive with real rebuttals across the five central criteria for evaluation.

\begin{table}[tb]
\centering
\small
\setlength{\tabcolsep}{3pt}
\begin{tabular}{@{}lccc@{}}
\toprule
\textbf{Dimension} & \textbf{real} & \textbf{PERA} & \textbf{baseline} \\
\midrule
Response Completeness & 9.261 & 8.934 & 5.298 \\
Logical Rebuttal Strength & 6.961 & 7.995 & 4.188 \\
Evidence Validity & 9.143 & 5.558 & 2.440 \\
Academic Dialogue Appropriateness & 9.266 & 8.944 & 5.311 \\
Consensus--Innovation Balance & 6.987 & 8.013 & 4.232 \\
\bottomrule
\end{tabular}
\caption{Detailed human evaluation mean scores (0--10) for three response types across the five criteria defined in Appendix A.}
\label{tab:human_eval_full_scores}
\end{table}

\begin{table*}[t]
\centering
\small
\begin{tabular}{lcccccc}
\toprule
    & \multicolumn{3}{c}{\textbf{GPT-5.2}} & \multicolumn{3}{c}{\textbf{DeepSeek V3.2}} \\
\cmidrule(lr){2-4} \cmidrule(lr){5-7}
\textbf{Metric} & \textbf{Baseline} & \textbf{PERA} & \textbf{Improvement} & \textbf{Baseline} & \textbf{PERA} & \textbf{Improvement} \\
\midrule
Response Completeness & 6.66 & \textbf{7.19} & +8.04\%$^{***}$ & 7.65 & \textbf{8.09} & +5.73\%$^{***}$ \\
\midrule
Logical Rebuttal Strength & 5.43 & \textbf{5.56} & +2.33\%$^{***}$ & 7.18 & \textbf{7.38} & +2.88\%$^{***}$ \\
\midrule
Evidence Validity & 6.44 & \textbf{6.86} & +5.95\%$^{***}$ & 5.70 & \textbf{6.23} & +9.40\%$^{***}$ \\
\midrule
Academic Dialogue Appropriateness & 8.46 & \textbf{8.48} & +0.28\%$^{***}$ & 8.53 & \textbf{8.62} & +0.97\%$^{***}$ \\
\midrule
Balance between Disciplinary Consensus and Innovation & 5.98 & \textbf{6.19} & +3.52\%$^{***}$ & 6.63 & \textbf{7.09} & +6.96\%$^{***}$ \\
\midrule
\textbf{Comprehensive Score} & 6.79 & \textbf{6.86} & +0.91\%$^{***}$ & 7.14 & \textbf{7.48} & +4.82\%$^{***}$ \\
\bottomrule
\end{tabular}%

\caption{LLM judge evaluation results comparing our retrieval-augmented approach (PERA) against baseline. Results are based on 1,824 evaluated samples. Statistical significance: $^{***}$ p $< 0.001$, $^{**}$ p $< 0.01$, $^{*}$ p $< 0.05$.}
\label{tab:llm_judge_eval}

\end{table*}

\begin{table*}[t]
\centering
\small

\begin{tabular}{lcccc}
\toprule
\textbf{Configuration} & \textbf{BLEU} & \textbf{ROUGE-2} & \textbf{ROUGE-L} & \textbf{BERTScore} \\
\midrule
\multicolumn{5}{l}{\textit{Group 1: Component Comparison (vs PERA)}} \\
\midrule
PERA & 0.0214 & 0.0746 & 0.1316 & 0.8559 \\
Only Positive & 0.0213 & 0.0742 & 0.1317 & 0.8549 \\
    & (-0.94\%$^{*}$) & (-0.54\%$^{**}$) & (-0.07\%) & (-0.12\%) \\
Only Negative+Zero & 0.0196 & 0.0717 & 0.1293 & 0.8552 \\
    & (-8.03\%$^{*}$) & (-3.86\%$^{***}$) & (-1.80\%$^{***}$) & (-0.09\%$^{***}$) \\

\midrule
\multicolumn{5}{l}{\textit{Group 2: Only Negative+Zero vs Baseline}} \\
\midrule
Baseline & 0.0122 & 0.0656 & 0.1228 & 0.8538 \\
Only Negative+Zero & 0.0196 & 0.0717 & 0.1293 & 0.8552 \\
    & (+60.83\%$^{***}$) & (+9.29\%$^{***}$) & (+5.24\%$^{***}$) & (+0.16\%$^{***}$) \\
\bottomrule
\end{tabular}

\caption{Ablation study results for core components based on DeepSeek V3. Group 1 compares Only Positive and Only Negative+Zero to \ours. Group 2 compares Only Negative+Zero to Baseline. Statistical significance: $^{***}$ p $< 0.001$, $^{**}$ p $< 0.01$, $^{*}$ p $< 0.05$.}
\label{tab:ablation_components}
\end{table*}

\paragraph{Answer to RQ1.}

PERA consistently outperforms the baseline across all LLM backbones and evaluation settings. Statistically significant improvements (p $< 0.05$) across configurations demonstrate the effectiveness of polarity-aware retrieval. Notably, the gains are particularly pronounced for smaller models, suggesting that retrieval augmentation provides substantial benefits when model capacity is limited. The cross-conference results on NeurIPS-500 further show that these gains remain stable under venue shift, confirming that polarity-aware example retrieval improves rebuttal generation quality with robust generalization.

\subsection{RQ2: Component Contribution Analysis}
\label{subsec:rq2_component_analysis}

To answer RQ2, we conduct ablation studies to investigate the contribution of each component in PERA's retrieval mechanism. Specifically, we examine the effects of positive examples, negative examples, and zero examples separately.

\paragraph{Experimental Design.}

We conduct ablation studies based on DeepSeek V3 to investigate the contribution of positive and negative examples in the retrieval database. We compare three configurations: (1) \textbf{Only Positive}: using only positive examples ($\mathcal{E}_{\text{pos}}$), (2) \textbf{Only Negative+Zero}: using only negative and zero examples ($\mathcal{E}_{\text{neg}} \cup \mathcal{E}_{\text{zero}}$), and (3) \textbf{PERA}: using all three types of examples. Additionally, we compare Only Negative+Zero against the Baseline to assess whether negative examples alone provide benefits.

\paragraph{Results and Analysis.}

Table~\ref{tab:ablation_components} shows that both positive and negative+zero examples are useful. Group 2 shows that Only Negative+Zero achieves significant improvements over Baseline (+60.83\% in BLEU, p $< 0.001$), confirming that negative examples contribute. Group 1 reveals that PERA outperforms Only Negative+Zero substantially (Only Negative+Zero is -8.03\% lower in BLEU, p $< 0.05$), while Only Positive performs similarly to PERA with only slight differences (Only Positive is -0.94\% lower in BLEU, p $< 0.05$). These findings indicate that positive examples play the primary role, while negative examples provide complementary benefits. A complementary component-level ablation that removes each retrieval signal (pattern matching, paper-level semantic retrieval, and review-level semantic retrieval) is provided in Appendix D, confirming that all three signals contribute and pattern matching has the largest overall empirical impact.

\paragraph{Answer to RQ2.}

Both positive and negative examples contribute to PERA's performance, but their roles differ. Positive examples are the primary driver of improvements, as evidenced by the minimal performance gap between Only Positive and PERA. Negative examples provide complementary benefits, as shown by the significant improvements of Only Negative+Zero over Baseline. PERA achieves the best performance, suggesting that learning from both successful and failed patterns enables the model to better understand what to emulate and what to avoid.

\section{Conclusion}
\label{sec:conclusion}

This paper introduces PERA, a retrieval-augmented framework for academic rebuttal generation that leverages polarity-aware historical review--rebuttal pairs. Our core insight is that post-rebuttal score changes offer a scalable, outcome-based signal of what makes a rebuttal effective, which can be operationalized at the retrieval and prompting level through a three-stage pipeline combining pattern matching, semantic search, and polarity-aware prompting. Across five LLM backbones and four evaluation paradigms (automatic, LLM-based, human, and cross-conference), PERA consistently outperforms baselines: positive examples drive most of the gains, while negative examples provide complementary cautionary signals that help the model avoid ineffective patterns. Notably, human evaluation confirms that PERA-generated rebuttals are competitive with real author responses on key argumentative dimensions, validating the practical utility of outcome-based polarity signals. These findings position polarity-aware retrieval as a practical aid for scholarly communication. Limitations include single-venue evaluation, embedding and retrieval sensitivity, and scaling overhead; future work will broaden validation and improve efficiency.

\section*{Ethical Statement}

\paragraph{Use of OpenReview Data.}
All data used in this study are publicly available from OpenReview.net and were collected in accordance with the platform's terms of service and the community norms governing the use of open peer review data.
Our dataset consists exclusively of historical review and rebuttal records from ICLR conferences between 2022 and 2025.

Importantly, this work does not use, reference, or derive any information from the ongoing or future review cycles (e.g., ICLR 2026 or later).
All data collection and analysis were completed prior to the ICLR 2026 review process, ensuring that no contemporaneous or privileged information was accessed or exploited.

\paragraph{Data Leakage and Temporal Separation.}
Consistent with responsible research practice for public peer-review data, we explicitly enforce a strict temporal separation between the data used for analysis and any active review processes.
Our framework is designed for retrospective analysis and offline evaluation only, and it does not incorporate or adapt to current, in-review submissions, reviews, or rebuttals.
As such, our work does not pose risks of data leakage into active peer review cycles.

\paragraph{Responsible Use and Scope.}
PERA is intended as a research prototype and author-assistance tool.
It is not designed to automate rebuttal writing or to strategically manipulate peer review outcomes.
We emphasize that any generated rebuttal content should be critically reviewed and adapted by human authors, who remain fully responsible for the final submission.

\paragraph{Use of AI Assistants.}
AI-assisted tools were used solely for language polishing and clarity improvement during manuscript preparation.
All technical content, experimental design, data analysis, and conclusions were produced and verified by the authors, who bear full responsibility for the final manuscript.

Overall, we believe this work complies with established ethical standards for the use of open peer-review data and follows principles of responsible and transparent research.

\bibliography{custom}

\appendix
\section*{Appendix}
\setcounter{secnumdepth}{2}

\newtcolorbox{promptbox}[1][]{
    colback=gray!5,
    colframe=gray!50!black,
    boxrule=0.5pt,
    arc=2pt,
    left=6pt,
    right=6pt,
    top=6pt,
    bottom=6pt,
    fontupper=\small,
    breakable,
    #1
}

\lstdefinestyle{promptstyle}{
    backgroundcolor=\color{gray!5},
    basicstyle=\small\ttfamily,
    breaklines=true,
    breakatwhitespace=true,
    prebreak=\raisebox{0ex}[0ex][0ex]{\ensuremath{\hookleftarrow}},
    frame=single,
    framesep=6pt,
    rulecolor=\color{gray!50!black},
    framerule=0.5pt,
    xleftmargin=12pt,
    xrightmargin=12pt,
    captionpos=b,
    abovecaptionskip=6pt,
    belowcaptionskip=6pt,
    showstringspaces=false,
    tabsize=2
}

\lstset{style=promptstyle}

\section{LLM as Judge}
\label{sec:evaluation framework}

Argument Quality Assessment (AQA) provides a structured theoretical lens for systematically evaluating argument validity through its classic tripartite framework: logical, dialectical, and rhetorical dimensions \cite{wenzel1990three,wachsmuth2017computational}. Specifically, the logical dimension focuses on the internal rigor of reasoning, encompassing the acceptability, relevance, and sufficiency of premises \cite{stab2017recognizing}. The dialectical dimension situates arguments within a dialogical context, assessing their responsiveness to counterpoints, contribution to discussion progression, and overall reasonableness \cite{habernal2017argumentation}. The rhetorical dimension concentrates on the clarity, credibility, and appropriateness of linguistic expression \cite{ziegenbein2023modeling}. This multidimensional framework aligns closely with the core task of rebuttal in peer review: a high-quality rebuttal must respond with logical rigor grounded in evidence, address reviewers' key concerns with dialectical acuity to advance problem-solving, and communicate with rhetorical professionalism and clarity. 

Building on this theoretical grounding and the technical capabilities of LLMs, we construct a structured, interpretable, and multidimensional framework for rebuttal quality assessment as shown in Table~\ref{tab:rebuttal_indices}. The framework decomposes the three quality dimensions into five operational first-level evaluation metrics adapted to the peer-review context: logical rebuttal strength \cite{stab2017recognizing}, evidence validity \cite{walton2016argument}, response completeness \cite{habernal2017argumentation}, academic dialogic appropriateness \cite{ziegenbein2023modeling}, and disciplinary consensus--innovation balance \cite{falk2023storyarg}. Among these, disciplinary consensus--innovation balance is a unique metric specifically designed for the peer-review scenario, directly corresponding to the dual evaluation of a study's rigor and novelty during review. It requires that a rebuttal be grounded in disciplinary consensus to demonstrate academic credibility while also clearly articulating its unique contribution that transcends existing knowledge \cite{falk2023storyarg}. Each metric is defined through refined second-level descriptions, requiring the model to generate scores and structured rationales.
\begin{table*}[t]
\centering
\small
\begin{tabular}{@{}>{\centering}m{2.2cm} >{\centering}m{2.2cm} >{\raggedright\arraybackslash}m{8.5cm}@{}}
\toprule
\textbf{Dimension} & \textbf{Index} & \multicolumn{1}{>{\centering\arraybackslash}m{8.5cm}}{\textbf{Definition}} \\
\midrule
Dialectical
& Response Completeness
& Evaluates whether the generated rebuttal systematically addresses all core concerns and objections raised in the original peer review without omissions. \\
\midrule
\multirowcell{2}[0pt]{Logical}
& Logical Rebuttal Strength
& Evaluates whether the internal argument structure of the generated rebuttal is rigorous, complies with logical reasoning rules, and is free from flaws or fallacies. \\
\cmidrule(lr){2-3}
& Evidence Validity
& Evaluates whether the supporting basis for the rebuttal's claims is specific, verifiable, authoritative, and highly relevant (e.g., experimental data, literature citations). \\
\midrule
\multirowcell{2}[0pt]{Rhetorical}
& Academic Dialogue Appropriateness
& Evaluates whether the rebuttal's communication posture meets academic community norms in peer review: respectful attitude, recognition of reviewer value, and maintenance of constructiveness/professional confidence. \\
\cmidrule(lr){2-3}
& Balance between Disciplinary Consensus and Innovation
& Evaluates the rebuttal's rhetorical strategy in citing disciplinary consensus (to build credibility) and clarifying innovative value (to achieve core persuasion). \\
\bottomrule
\end{tabular}
\caption{Evaluation Indices System for Academic Rebuttal Quality}
\label{tab:rebuttal_indices}
\end{table*}

\section{Detailed Dataset Analysis}
\label{sec:detailed_dataset_analysis}

We construct a comprehensive dataset of academic peer review rebuttals from the ICLR conference proceedings spanning 2022 to 2025. This dataset enables systematic analysis of effective rebuttal strategies by providing examples of successful, failed, and ineffective author responses, along with their corresponding impact on review scores. In this appendix, we describe our data collection process, present preliminary analyses of the dataset characteristics, and evaluate the quality of our categorization through LLM-based judgment experiments.

\subsection{Data Collection}
\label{subsec:data_collection}

Our dataset is constructed by crawling publicly available review data from OpenReview.net, a platform that hosts peer review processes for several major conferences including ICLR. We collect data at two critical time points: \textbf{T1}, corresponding to the initial review submission phase, and \textbf{T2}, corresponding to the final decision phase after author rebuttals \cite{huang2023makes}. Following the framework established in prior work, T1 represents reviewers' initial assessments before authors' rebuttals, while T2 captures reviewers' final decisions after considering authors' responses.

We develop a web crawler to systematically extract review data from OpenReview.net for ICLR conferences from 2022 to 2025. 

\begin{table}[tb]
\centering
\small
\begin{tabular}{lrrr}
\toprule
\textbf{Year} & \textbf{Papers} & \textbf{Reviews} & \textbf{Percentage} \\
\midrule
2022 & 3,194 & 12,308 & 12.25\% \\
2023 & 4,623 & 17,433 & 17.72\% \\
2024 & 6,911 & 26,631 & 26.50\% \\
2025 & 11,354 & 46,025 & 43.53\% \\
\midrule
\textbf{Total} & \textbf{26,082} & \textbf{102,397} & \textbf{100\%} \\
\bottomrule
\end{tabular}
\caption{Year-wise distribution of papers and reviews.}
\label{tab:year_distribution}
\end{table}

The raw crawled data contains 26,901 papers across four years. We apply several data cleaning steps to ensure data quality:

\begin{enumerate}[leftmargin=*]
    \item \textbf{Empty review filtering}: We discard papers with empty reviews, removing 819 papers (3.04\%) that lack any review content
    \item \textbf{Data validation}: We verify the integrity of score information, ensuring that both T1 and T2 scores are available for reviews where score changes are recorded
    \item \textbf{Format standardization}: We normalize the data format across different years, as the structure of OpenReview data has evolved over time
    \item \textbf{Deduplication}: We remove duplicate entries that may arise from multiple crawling sessions
\end{enumerate}

After cleaning, our final dataset contains 26,082 papers with 102,397 reviews. Table~\ref{tab:year_distribution} summarizes the data collection statistics by year.

\subsection{Preliminary Analysis}
\label{subsec:preliminary_analysis}

We conduct comprehensive preliminary analyses to understand the characteristics and distribution patterns of our dataset. These analyses reveal important insights about the review and rebuttal processes in academic peer review.

\subsubsection{Year-wise Distribution}

\begin{figure}[tb]
\centering
\includegraphics[width=\columnwidth]{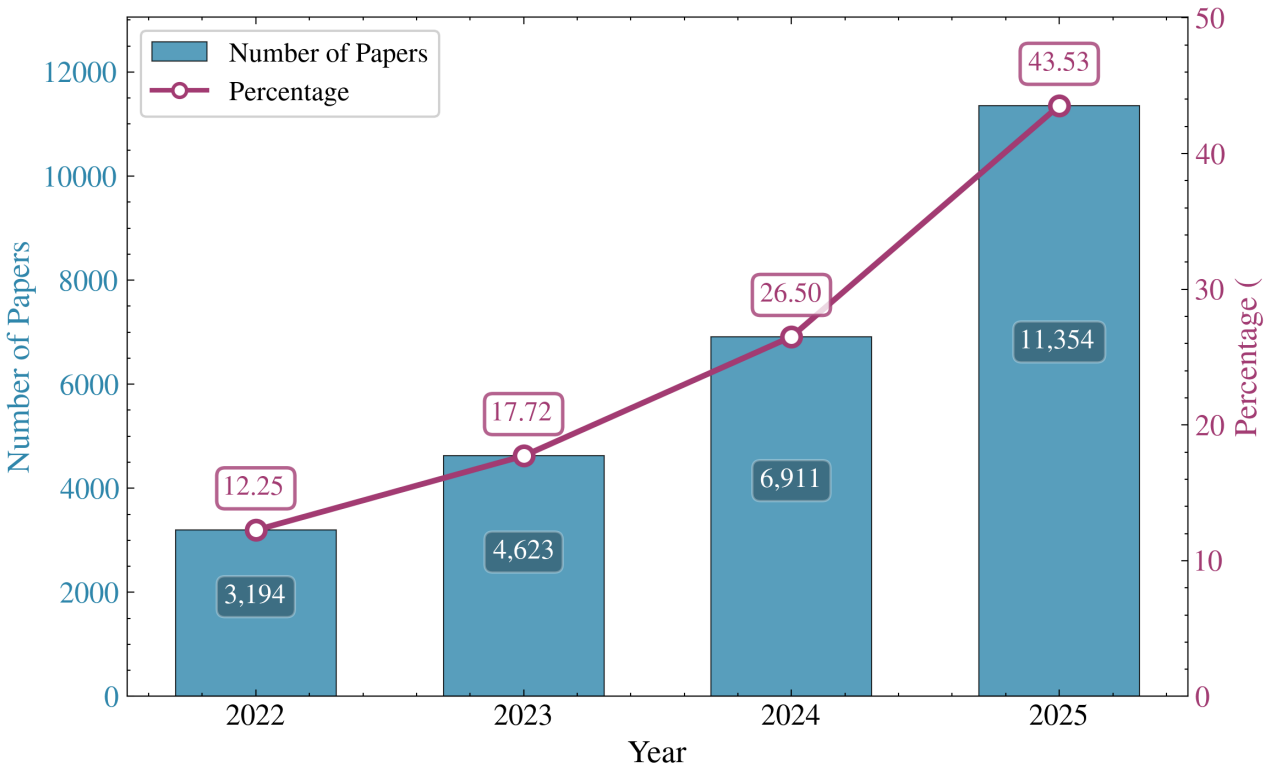}
\caption{Year-wise distribution of papers across the four-year period. The bar chart shows the number of papers per year from 2022 to 2025, with a secondary line plot showing the percentage contribution of each year. The chart clearly illustrates the growth trend, with 2025 having the highest number of submissions.}
\label{fig:year_distribution}
\end{figure}

Figure~\ref{fig:year_distribution} illustrates the distribution of papers across the four years in our dataset. The dataset shows a significant growth trend, with 2025 containing the largest portion (43.53\%) of papers. This growth reflects the increasing popularity of ICLR as a venue for machine learning research. Table~\ref{tab:year_distribution} provides detailed statistics.

\subsubsection{Score Change Distribution}

The distribution of score changes provides crucial insights into rebuttal effectiveness. Table~\ref{tab:score_change_dist} shows that the majority of reviews (78.86\%) maintain their scores after rebuttal, while 19.70\% show improvement and only 1.43\% show score decreases. This distribution reflects the challenging nature of improving review scores through rebuttals.

\begin{table}[tb]
\centering
\small

\begin{tabular}{lrrr}
\toprule
\textbf{Score Change} & \textbf{Count} & \textbf{Percentage} & \textbf{Avg T1 Score} \\
\midrule
Improvement  & 20,177 & 19.70\% & 4.63 \\
Unchanged  & 80,755 & 78.86\% & 4.88 \\
Decrease  & 1,465 & 1.43\% & 6.20 \\
\midrule
\textbf{Total} & \textbf{102,397} & \textbf{100\%} & 4.87 \\
\bottomrule
\end{tabular}
\caption{Distribution of score changes across all reviews. Reviews that improved have lower average initial scores (4.63), suggesting more room for improvement, while reviews that decreased had higher initial scores (6.20).}
\label{tab:score_change_dist}
\end{table}

Notably, reviews that eventually improved have a lower average initial score (4.63) compared to those that decreased (6.20), suggesting that lower-scored reviews have more room for improvement. Conversely, reviews that decreased had higher initial scores, indicating that even well-received papers can face score reductions after rebuttal.

\subsubsection{Rebuttal Coverage Analysis}

Table~\ref{tab:rebuttal_coverage} shows the rebuttal coverage across different categories. Overall, 75.78\% of reviews have associated rebuttals. Notably, reviews with score improvements have the highest rebuttal rate (96.58\%), while unchanged reviews have a lower rate (70.39\%). This pattern suggests that authors are more likely to provide rebuttals when they believe they can improve their scores.

\begin{table*}[t]
\centering
\small
\begin{tabular}{lrrr}
\toprule
\textbf{Score Change} & \textbf{With Rebuttal} & \textbf{Without Rebuttal} & \textbf{Coverage Rate} \\
\midrule
Improvement  & 19,486 & 691 & 96.58\% \\
Unchanged  & 56,841 & 23,914 & 70.39\% \\
Decrease  & 1,268 & 197 & 86.55\% \\
\midrule
\textbf{Total} & \textbf{77,595} & \textbf{24,802} & \textbf{75.78\%} \\
\bottomrule
\end{tabular}
\caption{Rebuttal coverage by review score change. Reviews with score improvements show the highest rebuttal rate, indicating authors' motivation to respond when improvement is possible.}
\label{tab:rebuttal_coverage}

\end{table*}

Table~\ref{tab:data_categorization} summarizes the distribution across these categories. Note that a paper can belong to multiple categories if it has reviews with different score-change conditions, reflecting the realistic scenario where different reviewers may respond differently to the same rebuttal.

\begin{table}[tb]
\centering
\small
\begin{tabular}{lrr}
\toprule
\textbf{Category} & \textbf{Papers} & \textbf{Percentage} \\
\midrule
Positive (score improvement) & 11,646 & 44.65\% \\
Zero (score unchanged) & 7,641 & 29.30\% \\
Negative (score decrease) & 1,170 & 4.49\% \\
Other & 6,111 & 23.43\% \\
\midrule
\textbf{Total (with overlaps)} & \textbf{26,568} & - \\
\textbf{Unique Papers} & \textbf{26,082} & \textbf{100\%} \\
\bottomrule
\end{tabular}
\caption{Distribution of papers across different categories. A paper can belong to multiple categories if it has reviews with different score-change conditions.}
\label{tab:data_categorization}

\end{table}

\subsection{LLM as Judge}
\label{subsec:llm_as_judge}

To validate the quality of our data categorization and assess whether human-like judgment can distinguish between positive and negative examples, we conduct experiments using Large Language Models (LLMs) as judges. These experiments evaluate whether LLMs can accurately identify which of two rebuttal examples (one positive, one negative) is more effective, based on the review-rebuttal pairs.

\subsubsection{Experimental Setup}

We construct a pairwise comparison task where an LLM judge is presented with two review-rebuttal pairs from our dataset. The LLM is asked to determine which pair represents a more effective rebuttal. We create 150 such pairs, with each pair containing one positive example and one negative example. The position of the positive and negative examples is randomized to avoid positional bias. The pairs are constructed using two methods:

\begin{enumerate}[leftmargin=*]
    \item \textbf{Ours}: We use our retrieval-based method to match positive and negative examples based on pattern matching and semantic similarity (see the main paper for details). Pattern matching is crucial because reviewers often influence each other's scoring decisions during the review process, making papers with similar review score patterns more comparable. Semantic search ensures that we compare rebuttals from papers in similar research domains, where the review context and evaluation criteria are more consistent. We employ the evaluation metrics proposed in the main paper to guide the LLM's judgment.
    
    \item \textbf{Random}: We randomly pair positive and negative examples without any matching strategy, serving as a baseline to assess the impact of our retrieval approach.
\end{enumerate}

We evaluate two LLM judges:
\begin{itemize}[leftmargin=*]
    \item \textbf{GPT-5.2}: OpenAI's GPT-5.2 model, representing state-of-the-art general-purpose LLMs
    \item \textbf{DeepSeek V3.2}: DeepSeek's V3.2 model, representing a strong open-source alternative
\end{itemize}

For each pair, we provide the LLM with the paper metadata (title, keywords, abstract), the reviewer's comments, and both rebuttals. The LLM is instructed to judge which rebuttal is more effective based on five dimensions: completeness, logical rigor, evidential support, academic tone, and innovation positioning.

\subsubsection{Results}

Our experiments demonstrate the effectiveness of the evaluation metrics proposed in the main paper in improving LLM judgment accuracy. We conduct two key comparisons: (1) comparing our retrieval-based pairing method against random pairing, and (2) evaluating the impact of using explicit evaluation criteria.

\begin{figure}[tb]
\centering
\includegraphics[width=\columnwidth]{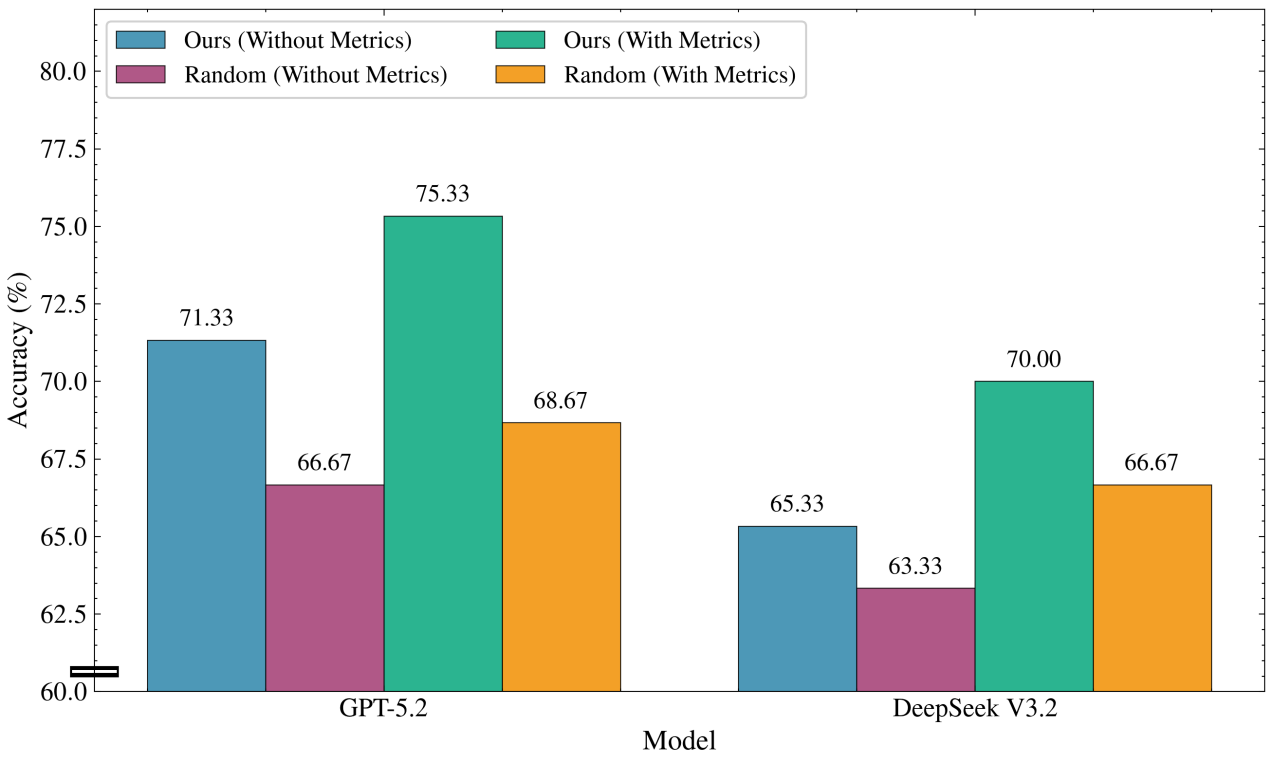}
\caption{Comparison of LLM judge accuracy rates across different configurations. The grouped bar chart compares accuracy rates with groups for each model (GPT-5.2, DeepSeek V3.2), with bars for each method (Ours, Random) and evaluation condition (With Metrics, Without Metrics). The chart clearly illustrates the advantage of our method over random pairing and the effectiveness of evaluation metrics.}
\label{fig:llm_judge_comparison}
\end{figure}

The corresponding main-paper results and Figure~\ref{fig:llm_judge_comparison} present the accuracy of LLM judges in identifying the correct (positive) example across different configurations, comparing both the use of evaluation metrics and pairing methods.

The results demonstrate two key findings:

\begin{enumerate}[leftmargin=*]
    \item \textbf{Effectiveness of evaluation metrics}: By employing the evaluation metrics proposed in the main paper, we observe significant improvements in LLM judgment accuracy across all configurations. When using our retrieval-based pairing method, GPT-5.2 achieves 75.33\% accuracy with metrics (compared to 71.33\% without metrics), and DeepSeek V3.2 achieves 70.00\% accuracy with metrics (compared to 65.33\% without metrics), representing improvements of 4.00\% and 4.67\%, respectively. Similarly, with random pairing, GPT-5.2 shows an improvement of 2.00\% (68.67\% vs. 66.67\%) and DeepSeek V3.2 shows an improvement of 3.34\% (66.67\% vs. 63.33\%). This demonstrates that the structured evaluation framework, which includes explicit criteria for completeness, logical rigor, evidential support, academic tone, and innovation positioning, enables LLMs to make more accurate judgments and validates the effectiveness of our proposed evaluation metrics.
    
    \item \textbf{Our method outperforms Random}: Our retrieval-based pairing method consistently achieves higher accuracy than random pairing across both evaluation conditions. Without metrics, GPT-5.2 shows a 4.66\% advantage (71.33\% vs. 66.67\%) and DeepSeek V3.2 shows a 2.00\% advantage (65.33\% vs. 63.33\%). With metrics, GPT-5.2 shows a 6.66\% advantage (75.33\% vs. 68.67\%) and DeepSeek V3.2 shows a 3.33\% advantage (70.00\% vs. 66.67\%). This validates the importance of matching papers with similar review score patterns and semantic domains, as reviewers' decisions are influenced by both the review context and the research domain. The advantage of our method is further amplified when combined with explicit evaluation metrics.
\end{enumerate}

\subsubsection{Implications}

The LLM judge experiments provide several important insights:

\begin{itemize}[leftmargin=*]
    \item \textbf{Validation of categorization}: The fact that LLMs can distinguish between positive and negative examples with reasonable accuracy (66\%-75\%) validates our data categorization approach. The score change serves as a meaningful signal for rebuttal effectiveness.
    
    \item \textbf{Importance of pattern matching}: The superior performance of our method highlights the importance of comparing rebuttals from papers with similar review score patterns. As reviewers influence each other's decisions during the review process, papers with similar patterns provide a more controlled comparison environment.
    
    \item \textbf{Importance of semantic search}: Matching papers from similar research domains ensures that the review context and evaluation criteria are comparable, making the comparison more meaningful and the judgment task more reliable.
    
    \item \textbf{Retrieval quality matters}: The performance advantage of our method over random pairing demonstrates that careful example selection significantly improves evaluation quality, and this advantage is consistent across different models and evaluation conditions.
\end{itemize}

\subsubsection{Prompt Templates for LLM as Judge}
\label{app:llm_judge_dataset_prompts}

The free-form and metrics-guided pairwise-comparison prompts used in this experiment are provided in Appendix~\ref{app:main_experiment_prompt}. The separate scoring prompt used for generated-rebuttal evaluation is provided in Appendix~\ref{app:llm_judge_eval_prompt}.

\section{Cross-Conference Evaluation on NeurIPS}
\label{app:nips500_cross_conf}

To examine external validity, we build a cross-conference test set from NeurIPS 2025 and evaluate whether PERA's gains transfer beyond the ICLR-centered setting.

\subsection{Data Source and Construction}

Following a process consistent with Appendix~\ref{subsec:data_collection}, we crawl public OpenReview records from the NeurIPS 2025 conference and construct evaluation instances at the paper--review level. We then apply the same cleaning principles as in the main dataset pipeline (valid text fields, consistent formatting, and deduplication of malformed/duplicate entries).

To keep the cross-conference test balanced and comparable, we sample \textbf{500 papers} and retain \textbf{one representative review per paper}. For each selected review, we generate one baseline rebuttal and one PERA rebuttal under the same backbone-specific prompting setup used in the main experiments.

\subsection{Evaluation Protocol}

The evaluation protocol is aligned with RQ1 in the main text:
\begin{itemize}[leftmargin=*]
    \item \textbf{Backbones}: GPT-4.1 and DeepSeek-V3;
    \item \textbf{Metrics}: BLEU, ROUGE-2, ROUGE-L, and BERTScore;
    \item \textbf{Comparison}: baseline vs. PERA under matched model settings.
\end{itemize}

\subsection{Findings}

The corresponding main-paper results show three stable patterns. First, the direction of improvement is preserved under conference shift: PERA outperforms baseline for both backbones on all four automatic metrics. Second, the largest relative gains remain on BLEU and ROUGE-2, consistent with the main ICLR setting. Third, while absolute scores are slightly lower than in-domain settings, the relative gains remain substantial, indicating that polarity-aware retrieval contributes robustly under venue/domain shift rather than only in a single-conference regime.

\section{Supplementary Ablation: Stronger Baseline and Retrieval Components}
\label{app:stronger_baseline_ablation}

\subsection{Stronger Baseline Comparison}
\label{app:stronger_baseline_subsec}

We introduce a stronger baseline to control for potential gains from prompt engineering and static demonstrations. This baseline uses the same detailed task instruction as PERA, but replaces dynamic retrieval with a fixed positive exemplar (default: the first positive example). As shown in Table~\ref{tab:retrieval_component_ablation} (Group A), PERA consistently outperforms this stronger baseline across all metrics, and all differences are significant at p $< 0.001$.

\subsection{Retrieval Component Ablation}
\label{app:retrieval_components_subsec}

We further conduct component-level ablations by removing each retrieval signal: score-pattern matching, paper-level semantic retrieval, and review-level semantic retrieval. As shown in Table~\ref{tab:retrieval_component_ablation} (Group B), removing any component causes performance degradation, and most differences are significant at p $< 0.001$. Removing pattern matching yields the largest drop, indicating that score-trajectory alignment provides critical information beyond semantic similarity. Overall, these results show that PERA's gains come from the synergy of multiple retrieval signals rather than a single component.

\begin{table*}[t!]
\centering
\small

\begin{tabular}{lcccc}
\toprule
\textbf{Configuration} & \textbf{BLEU} & \textbf{ROUGE-2} & \textbf{ROUGE-L} & \textbf{BERTScore} \\
\midrule
PERA & 0.0214 & 0.0746 & 0.1316 & 0.8559 \\
\midrule
\multicolumn{5}{l}{\textit{Group A: Stronger Baseline Comparison (vs PERA)}} \\
\midrule
Stronger Baseline & 0.0213 & 0.0735 & 0.1310 & 0.8495 \\
 & (-0.47\%$^{***}$) & (-1.47\%$^{***}$) & (-0.46\%$^{***}$) & (-0.75\%$^{***}$) \\
\midrule
\multicolumn{5}{l}{\textit{Group B: Retrieval Component Ablation (vs PERA)}} \\
\midrule
w/o Pattern Matching & 0.0204 & 0.0731 & 0.1302 & 0.8539 \\
 & (-4.67\%$^{***}$) & (-2.01\%$^{***}$) & (-1.06\%$^{***}$) & (-0.23\%$^{***}$) \\
\midrule
w/o Paper-level Semantic & 0.0211 & 0.0746 & 0.1314 & 0.8542 \\
 & (-1.40\%$^{***}$) & (0.00\%) & (-0.15\%$^{***}$) & (-0.20\%$^{***}$) \\
\midrule
w/o Review-level Semantic & 0.0207 & 0.0740 & 0.1311 & 0.8550 \\
 & (-3.27\%$^{***}$) & (-0.80\%$^{***}$) & (-0.38\%$^{***}$) & (-0.11\%$^{***}$) \\
\bottomrule
\end{tabular}

\caption{Supplementary ablations on DeepSeek-V3. Group A compares PERA with a stronger fixed-exemplar baseline. Group B removes one retrieval signal at a time. Relative changes are computed against PERA. Statistical significance: $^{***}$ p $< 0.001$, $^{**}$ p $< 0.01$, $^{*}$ p $< 0.05$.}
\label{tab:retrieval_component_ablation}
\end{table*}

\section{RQ3: Hyperparameter Sensitivity Analysis}
\label{app:rq3_main}

To answer RQ3, we analyze the impact of four key hyperparameters on PERA's performance: (1) the pattern matching threshold $\theta_{\text{pattern}}$, (2) the number of top-$K$ similar papers retrieved, (3) the number of top-$K_r$ similar reviews retrieved, and (4) the ratio of positive, negative, and zero examples.

\paragraph{Experimental Design.}
We conduct systematic grid search experiments on a subset of 100 papers with 186 reviews from the test dataset, using DeepSeek V3 as the backbone model. For each hyperparameter, we test multiple values while keeping others fixed at their default settings. Performance is evaluated using BLEU scores to enable consistent comparison across configurations. To examine cross-model robustness, we additionally run the same sensitivity analysis on five LLM backbones; detailed results are reported in Appendix~\ref{app:rq3_cross_model}. The single-model experimental setup is detailed in Appendix~\ref{app:hyperparameter_design}.

\begin{figure*}[t]
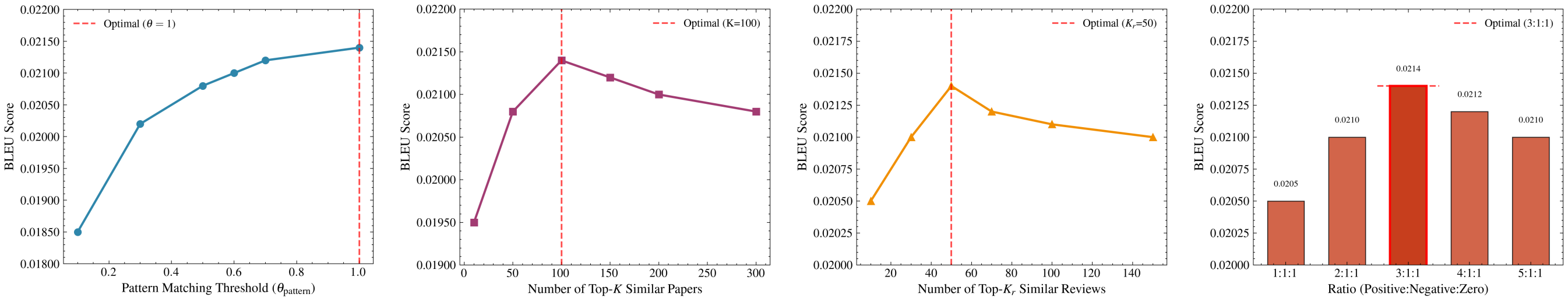

\centering
\begin{subfigure}[b]{0.24\textwidth}
\centering
\includegraphics[width=\textwidth]{Figures/hyperparameter_theta.pdf}
\caption{Pattern matching $\theta_{\text{pattern}}$}
\label{fig:hyperparameter_theta}
\end{subfigure}
\hfill
\begin{subfigure}[b]{0.24\textwidth}
\centering
\includegraphics[width=\textwidth]{Figures/hyperparameter_k.pdf}
\caption{Number of top-$K$ papers}
\label{fig:hyperparameter_k}
\end{subfigure}
\hfill
\begin{subfigure}[b]{0.24\textwidth}
\centering
\includegraphics[width=\textwidth]{Figures/hyperparameter_kr.pdf}
\caption{Number of top-$K_r$ reviews}
\label{fig:hyperparameter_kr}
\end{subfigure}
\hfill
\begin{subfigure}[b]{0.24\textwidth}
\centering
\includegraphics[width=\textwidth]{Figures/hyperparameter_ratio.pdf}
\caption{positive : negative : zero}
\label{fig:hyperparameter_ratio}
\end{subfigure}
\caption{Hyperparameter sensitivity analysis showing performance variations across different hyperparameter settings. Optimal performance with $\theta_{\text{pattern}} = 1$, $K = 100$, $K_r = 50$, and ratio $3:1:1$.}
\label{fig:hyperparameter_analysis}
\end{figure*}

\paragraph{Results and Analysis.}
Figure~\ref{fig:hyperparameter_analysis} illustrates the sensitivity of PERA to these hyperparameters. The analysis reveals that our approach is sensitive to hyperparameter choices, with performance varying across different settings. Through systematic grid search, we identify the optimal configuration: $\theta_{\text{pattern}} = 1$, $K = 100$, $K_r = 50$, and the ratio of positive:negative:zero examples = $3:1:1$. This configuration achieves the best balance between retrieval quality and computational efficiency. The cross-model supplementary study in Appendix~\ref{app:rq3_cross_model} further shows that the best-performing settings are highly consistent across models.

\paragraph{Answer to RQ3.}
PERA is sensitive to hyperparameters and requires tuning. The optimal configuration emphasizes positive examples (ratio $3:1:1$), consistent with our component analysis findings. Moderate values for $K$ (100) and $K_r$ (50) provide sufficient retrieval scope without introducing noise, while $\theta_{\text{pattern}} = 1$ ensures strict pattern matching for polarity alignment. Importantly, the supplementary cross-model analysis (Appendix~\ref{app:rq3_cross_model}) indicates that these settings generalize well across different LLM backbones with only minor model-specific deviations.

\section{Experimental Design for Hyperparameter Analysis}
\label{app:hyperparameter_design}

This appendix provides the detailed experimental design and configuration details for the hyperparameter analysis in Section~\ref{app:rq3_main}.

\noindent\textbf{Dataset:} The hyperparameter analysis is conducted on a subset of 100 papers with 186 reviews from the test dataset.

\noindent\textbf{Model:} All experiments are performed using DeepSeek V3 as the backbone language model.

\noindent\textbf{Hyperparameters Analyzed:}
\begin{itemize}
    \item Pattern matching threshold $\theta_{\text{pattern}}$: Tested across multiple values to determine the optimal filtering threshold.
    \item Top-$K$ similar papers: Varied to analyze the impact of retrieval scope on performance.
    \item Top-$K_r$ similar reviews: Adjusted to examine the effect of review-level retrieval granularity.
    \item Ratio of positive:negative:zero examples: Systematically explored different combinations to find the optimal balance.
\end{itemize}
\noindent\textbf{Evaluation Metrics:} The hyperparameter sensitivity is evaluated using the same automatic metrics (BLEU) as the main experiments, enabling consistent comparison across different configurations.

\section{Supplementary RQ3 Study: Cross-Model Hyperparameter Robustness}
\label{app:rq3_cross_model}

To further strengthen RQ3, we conduct a cross-model sensitivity analysis over five LLM backbones (DeepSeek-V3, DeepSeek-R1, Kimi K2, Gemini 2.5 Flash, and GPT-4.1). For each backbone, we sweep all four key hyperparameters and report BLEU for direct comparability with the main RQ3 setting.

Overall, the best values cluster in narrow ranges: $\theta_{\text{pattern}} \in [0.75, 1.0]$ (most at 1.0), $K \in [100, 120]$, $K_r \in [50, 70]$, and ratio mostly $3{:}1{:}1$ (with one model preferring $4{:}1{:}1$). This supports that PERA does not rely on a single model-specific configuration and exhibits robust hyperparameter behavior across architectures.

Detailed per-parameter sensitivity results are reported in Table~\ref{tab:rq3_theta_cross_model} (pattern threshold $\theta_{\text{pattern}}$), Table~\ref{tab:rq3_k_cross_model} (top-$K$ papers), Table~\ref{tab:rq3_kr_cross_model} (top-$K_r$ reviews), and Table~\ref{tab:rq3_ratio_cross_model} (example ratio). The consolidated model-wise best configurations are summarized in Table~\ref{tab:rq3_optimal_config_cross_model}.

\begin{table}[t]
\centering
\footnotesize
\setlength{\tabcolsep}{4pt}

\begin{tabular}{lccccc}
\toprule
\textbf{$\theta_{\text{pattern}}$} & \textbf{DS-V3} & \textbf{DS-R1} & \textbf{Kimi K2} & \textbf{Gemini} & \textbf{GPT-4.1} \\
\midrule
0    & 0.01847 & 0.01859 & 0.01836 & 0.01828 & 0.01844 \\
0.25 & 0.02014 & 0.02023 & 0.02011 & 0.01998 & 0.02019 \\
0.5  & 0.02073 & 0.02084 & 0.02065 & 0.02054 & 0.02078 \\
0.75 & 0.02114 & 0.02129 & 0.02119 & \textbf{0.02103} & 0.02124 \\
1.0  & \textbf{0.02140} & \textbf{0.02156} & \textbf{0.02146} & 0.02089 & \textbf{0.02136} \\
\bottomrule
\end{tabular}

\caption{Cross-model sensitivity to pattern matching threshold $\theta_{\text{pattern}}$ (BLEU). Bold indicates the best value for each model.}
\label{tab:rq3_theta_cross_model}
\end{table}

\begin{table}[t]
\centering
\footnotesize
\setlength{\tabcolsep}{4pt}

\begin{tabular}{lccccc}
\toprule
\textbf{$K$} & \textbf{DS-V3} & \textbf{DS-R1} & \textbf{Kimi K2} & \textbf{Gemini} & \textbf{GPT-4.1} \\
\midrule
10  & 0.01943 & 0.01952 & 0.01938 & 0.01947 & 0.01949 \\
50  & 0.02071 & 0.02083 & 0.02066 & 0.02077 & 0.02079 \\
100 & \textbf{0.02140} & 0.02144 & 0.02127 & \textbf{0.02101} & \textbf{0.02137} \\
120 & 0.02123 & \textbf{0.02157} & \textbf{0.02151} & 0.02093 & 0.02131 \\
150 & 0.02114 & 0.02139 & 0.02139 & 0.02088 & 0.02122 \\
200 & 0.02098 & 0.02113 & 0.02128 & 0.02074 & 0.02113 \\
300 & 0.02076 & 0.02098 & 0.02114 & 0.02063 & 0.02104 \\
\bottomrule
\end{tabular}

\caption{Cross-model sensitivity to top-$K$ retrieved papers (BLEU). Bold indicates the best value for each model.}
\label{tab:rq3_k_cross_model}
\end{table}

\begin{table}[t]
\centering
\footnotesize
\setlength{\tabcolsep}{4pt}

\begin{tabular}{lccccc}
\toprule
\textbf{$K_r$} & \textbf{DS-V3} & \textbf{DS-R1} & \textbf{Kimi K2} & \textbf{Gemini} & \textbf{GPT-4.1} \\
\midrule
10  & 0.02043 & 0.02052 & 0.02036 & 0.02047 & 0.02049 \\
30  & 0.02093 & 0.02102 & 0.02083 & 0.02094 & 0.02098 \\
50  & \textbf{0.02140} & 0.02145 & \textbf{0.02149} & \textbf{0.02103} & 0.02129 \\
70  & 0.02114 & \textbf{0.02155} & 0.02136 & 0.02084 & \textbf{0.02139} \\
100 & 0.02103 & 0.02123 & 0.02133 & 0.02074 & 0.02119 \\
150 & 0.02092 & 0.02112 & 0.02122 & 0.02066 & 0.02111 \\
\bottomrule
\end{tabular}

\caption{Cross-model sensitivity to top-$K_r$ retrieved reviews (BLEU). Bold indicates the best value for each model.}
\label{tab:rq3_kr_cross_model}
\end{table}

\begin{table}[t]
\centering
\footnotesize
\setlength{\tabcolsep}{4pt}

\begin{tabular}{lccccc}
\toprule
\textbf{Ratio} & \textbf{DS-V3} & \textbf{DS-R1} & \textbf{Kimi K2} & \textbf{Gemini} & \textbf{GPT-4.1} \\
\midrule
1:1:1 & 0.02042 & 0.02053 & 0.02036 & 0.02027 & 0.02044 \\
2:1:1 & 0.02091 & 0.02102 & 0.02083 & 0.02074 & 0.02093 \\
3:1:1 & \textbf{0.02140} & \textbf{0.02157} & \textbf{0.02145} & 0.02094 & \textbf{0.02140} \\
4:1:1 & 0.02112 & 0.02133 & 0.02124 & \textbf{0.02095} & 0.02123 \\
5:1:1 & 0.02094 & 0.02122 & 0.02113 & 0.02089 & 0.02112 \\
\bottomrule
\end{tabular}

\caption{Cross-model sensitivity to example ratio (positive:negative:zero, BLEU). Bold indicates the best value for each model.}
\label{tab:rq3_ratio_cross_model}
\end{table}

\begin{table}[t]
\centering
\small

\begin{tabular}{lcccc}
\toprule
\textbf{Model} & \textbf{$\theta_{\text{pattern}}$} & \textbf{$K$} & \textbf{$K_r$} & \textbf{Ratio} \\
\midrule
DeepSeek-V3 & \textbf{1.0} & \textbf{100} & \textbf{50} & \textbf{3:1:1} \\
DeepSeek-R1 & \textbf{1.0} & \textbf{120} & \textbf{70} & \textbf{3:1:1} \\
Kimi K2 & \textbf{1.0} & \textbf{120} & \textbf{50} & \textbf{3:1:1} \\
Gemini 2.5 Flash & \textbf{0.75} & \textbf{100} & \textbf{50} & \textbf{4:1:1} \\
GPT-4.1 & \textbf{1.0} & \textbf{100} & \textbf{70} & \textbf{3:1:1} \\
\bottomrule
\end{tabular}

\caption{Model-wise optimal hyperparameter configurations from the cross-model RQ3 study.}
\label{tab:rq3_optimal_config_cross_model}
\end{table}

\section{Human Annotator Evaluation}
\label{app:human_eval}

This appendix reports detailed human evaluation results for rebuttal quality. We use three independent annotators (R1--R3) and evaluate the same 1,824 test items used in the main experiments.

\subsection{Data and Protocol}

Each item includes three candidate responses (\textit{real}, \textit{PERA}, \textit{baseline}). Annotators rate all candidates on the five criteria in Table~\ref{tab:rebuttal_indices} using a unified 10-point Likert scale. All statistics below are computed on triplet-complete items (\(N=1{,}822\)); compared with the 1,824 main-test items, two items are excluded here due to incomplete triplet annotations.

\subsection{Main Human Results Across Five Dimensions}

The main paper reports the full criterion-level mean scores. This appendix focuses on complementary visual, inferential, and reliability analyses.

\begin{figure}[t]
\centering
\IfFileExists{Figures/radar_item_mean_over_raters_by_cond.pdf}
{\includegraphics[width=0.95\linewidth]{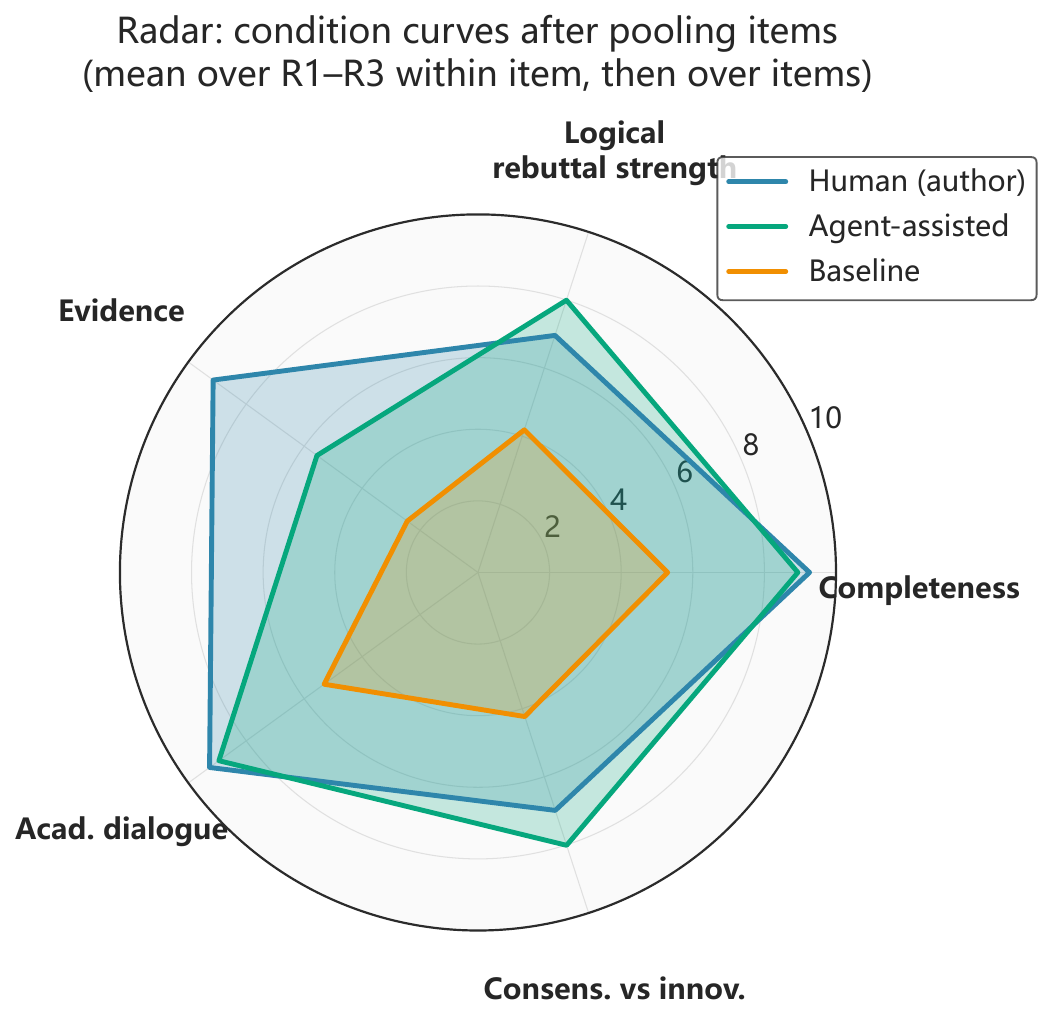}}
{\fbox{\parbox{0.92\linewidth}{\centering Missing figure: \texttt{../figures\_en/radar\_item\_mean\_over\_raters\_by\_cond.png}}}}
\caption{Criterion-level profile (radar) for \textit{real}, \textit{PERA}, and \textit{baseline}.}
\label{fig:human_eval_radar_appendix}
\end{figure}

\begin{figure}[t]
\centering
\IfFileExists{Figures/boxen_item_mean5_by_condition.pdf}
{\includegraphics[width=0.95\linewidth]{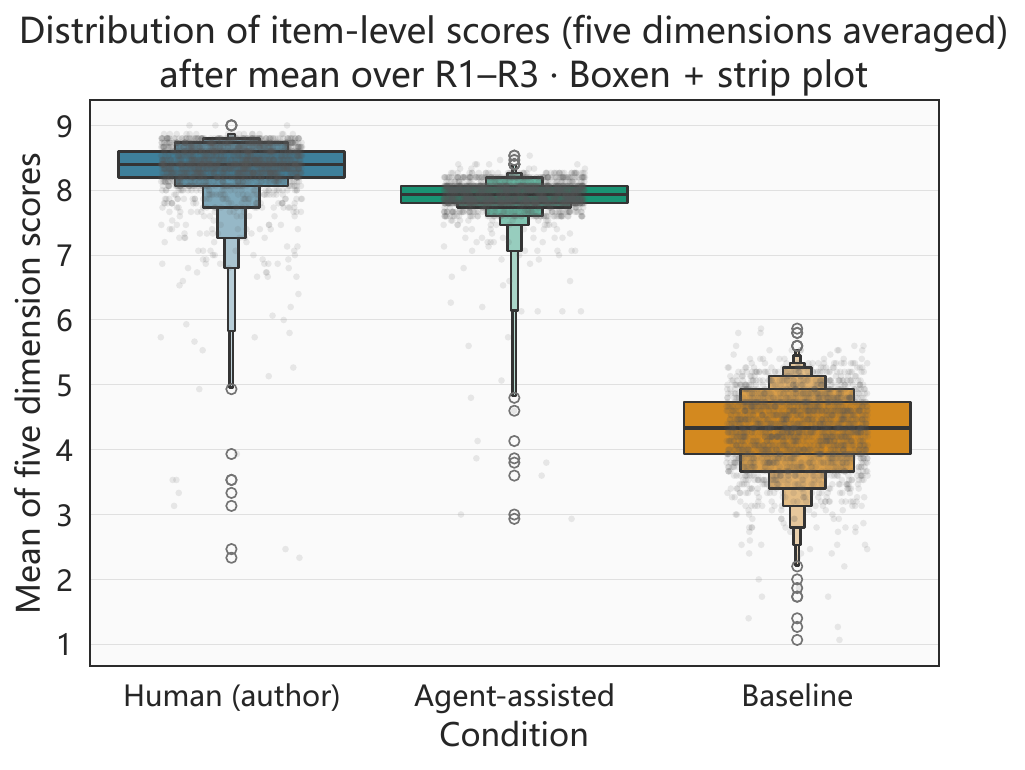}}
{\fbox{\parbox{0.92\linewidth}{\centering Missing figure: \texttt{../figures\_en/boxen\_item\_mean5\_by\_condition.png}}}}
\caption{Item-level score spread and central tendency (boxen) for \textit{real}, \textit{PERA}, and \textit{baseline}.}
\label{fig:human_eval_boxen_appendix}
\end{figure}

\begin{figure}[t]
\centering
\IfFileExists{Figures/ecdf_item_mean_by_condition.pdf}
{\includegraphics[width=0.95\linewidth]{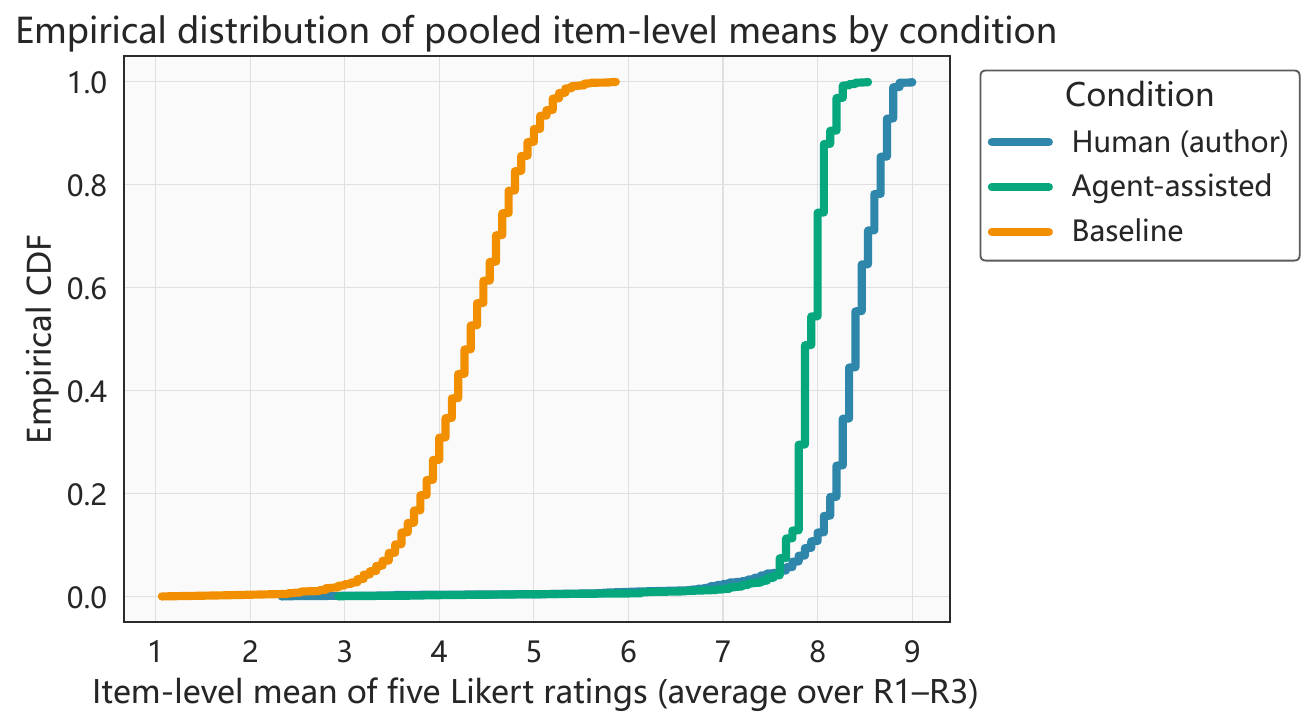}}
{\fbox{\parbox{0.92\linewidth}{\centering Missing figure: \texttt{../figures\_en/ecdf\_item\_mean\_by\_condition.png}}}}
\caption{ECDF of item-level mean scores by condition. The \textit{PERA} curve is consistently right-shifted relative to \textit{baseline}, indicating distribution-level gains beyond mean differences.}
\label{fig:human_eval_ecdf_appendix}
\end{figure}

\begin{figure}[t]
\centering
\IfFileExists{Figures/stacked_prefer_by_annotator.pdf}
{\includegraphics[width=0.95\linewidth]{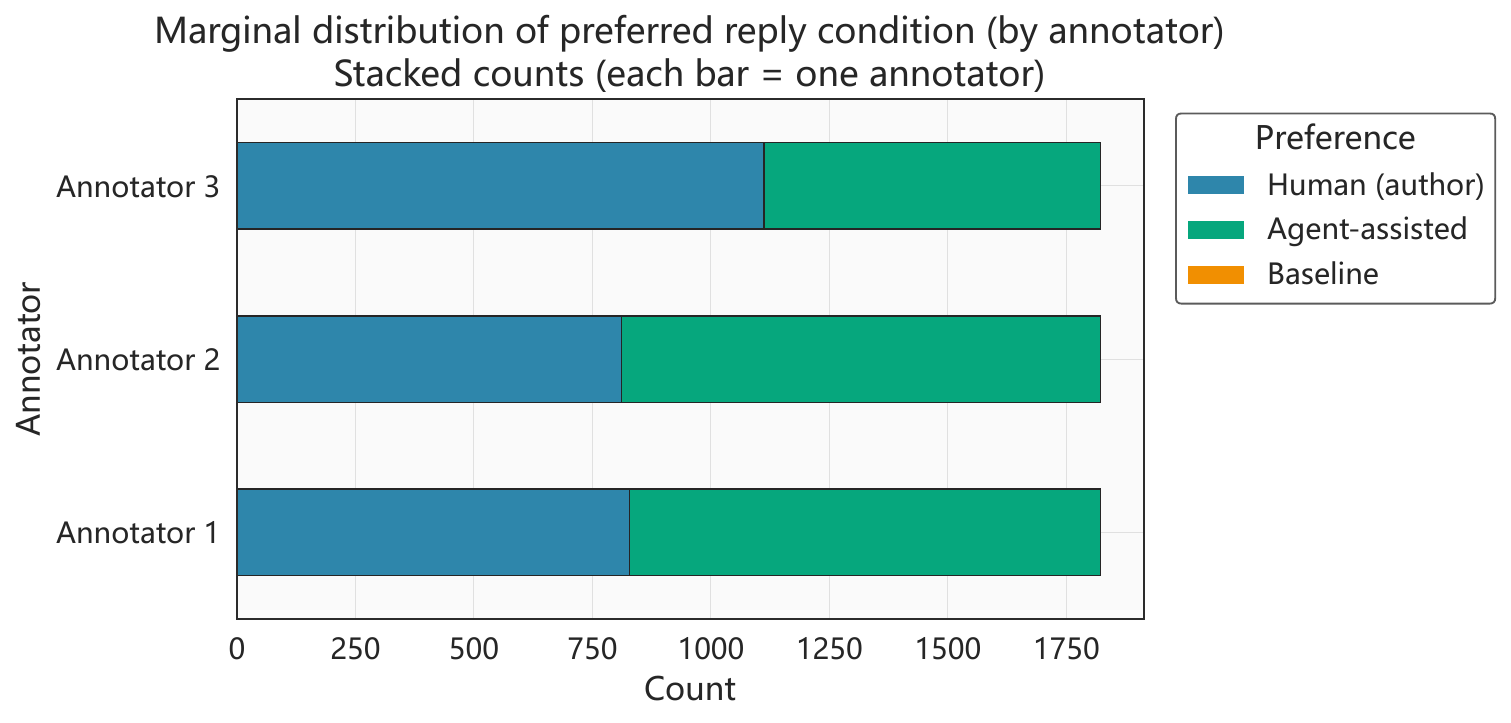}}
{\fbox{\parbox{0.92\linewidth}{\centering Missing figure: \texttt{../figures\_en/stacked\_prefer\_by\_annotator.png}}}}
\caption{Annotator-level preference distribution in human evaluation. The plot shows preference proportions for each annotator across \textit{real}, \textit{PERA}, and \textit{baseline}.}
\label{fig:human_eval_prefer_only}
\end{figure}

The main-paper results, together with Figure~\ref{fig:human_eval_radar_appendix}, Figure~\ref{fig:human_eval_boxen_appendix}, and Figure~\ref{fig:human_eval_ecdf_appendix}, provide the main score-based evidence.

The main paper gives the criterion-level mean comparison and shows that \textit{PERA} consistently improves over \textit{baseline} on all five criteria. The largest gains appear on \textit{Logical Rebuttal Strength} and \textit{Consensus--Innovation Balance}, indicating that the main advantage of \textit{PERA} is concentrated in argumentative quality and innovation positioning.

Figure~\ref{fig:human_eval_radar_appendix} provides a profile-level view across dimensions. The relative geometry of the three polygons is stable: \textit{PERA} remains clearly separated from \textit{baseline} across all axes, while staying closer to \textit{real} on most dimensions.

Figure~\ref{fig:human_eval_boxen_appendix} further shows item-level spread and central tendency. Compared with \textit{baseline}, \textit{PERA} exhibits a clear upward shift in central mass with substantial overlap reduction in lower-score regions.

Figure~\ref{fig:human_eval_ecdf_appendix} complements this view from a cumulative-distribution perspective. The \textit{PERA} curve is consistently right-shifted relative to \textit{baseline}, confirming a distribution-level dominance pattern beyond mean differences.

\paragraph{Preference Pattern Analysis.}
Figure~\ref{fig:human_eval_prefer_only} summarizes annotator-level preference proportions and reveals a non-trivial but interpretable structure: two annotators (R1 and R2) lean toward \textit{PERA}, while one annotator (R3) leans toward \textit{real}. At the aggregate majority-vote level, \textit{real} and \textit{PERA} remain very close (924 vs. 898), and \textit{baseline} receives no majority-vote wins. This preference pattern is consistent with the score-based conclusion that \textit{PERA} is strongly better than baseline and broadly competitive with real rebuttals.

\subsection{Condition Comparison with Confidence Intervals}

\begin{table*}[t]
\centering
\small
\begin{tabular}{lrr}
\toprule
\textbf{Dimension} & \textbf{real $-$ PERA (95\% CI)} & \textbf{PERA $-$ baseline (95\% CI)} \\
\midrule
Response Completeness & \(0.327\) \([0.302, 0.351]\) & \(3.636\) \([3.580, 3.694]\) \\
Logical Rebuttal Strength & \(-1.034\) \([-1.040, -1.028]\) & \(3.807\) \([3.750, 3.861]\) \\
Evidence Validity & \(3.585\) \([3.541, 3.631]\) & \(3.117\) \([3.084, 3.152]\) \\
Academic Dialogue Appropriateness & \(0.321\) \([0.299, 0.342]\) & \(3.633\) \([3.578, 3.686]\) \\
Balance between Disciplinary Consensus and Innovation & \(-1.025\) \([-1.031, -1.020]\) & \(3.781\) \([3.724, 3.840]\) \\
\bottomrule
\end{tabular}
\caption{Paired mean differences with 95\% clustered-bootstrap CIs on triplet-complete items. Positive values indicate the left system is higher.}
\label{tab:human_eval_condition_diff}
\end{table*}

Table~\ref{tab:human_eval_condition_diff} refines the comparison with uncertainty-aware effect sizes. Compared with \textit{PERA}, \textit{real} remains stronger in completeness-, evidence-, and dialogue-oriented dimensions, whereas \textit{PERA} is stronger in logical rebuttal strength and innovation-balance framing. Importantly, all \textit{PERA$-$baseline} intervals are strictly positive, indicating robust gains over baseline across all five dimensions.

Across all five dimensions, Friedman tests over the three conditions reject equality at \(p < 0.001\), confirming that condition effects are not attributable to random fluctuation.

\subsection{Additional Reliability Note}

To ensure that the dimensional comparisons are stable, we also compute inter-annotator agreement statistics (Fleiss' $\kappa$, pairwise Cohen's $\kappa$, and rank-level Spearman correlations). These diagnostics are supportive and are not used as the primary evidence for model comparison.

\begin{table}[t]
\centering
\footnotesize
\begin{tabular}{ll}
\toprule
\textbf{Metric} & \textbf{Value} \\
\midrule
Fleiss' $\kappa$ (95\% CI) & 0.225 [0.194, 0.255] \\
Cohen's $\kappa$ (R1 vs R2) & 0.325 \\
Cohen's $\kappa$ (R1 vs R3) & 0.209 \\
Cohen's $\kappa$ (R2 vs R3) & 0.170 \\
Spearman $\rho$ (R1 vs R2) & 0.592 \\
Spearman $\rho$ (R1 vs R3) & 0.583 \\
Spearman $\rho$ (R2 vs R3) & 0.612 \\
\bottomrule
\end{tabular}
\caption{Inter-annotator reliability statistics on triplet-complete items.}
\label{tab:human_eval_reliability}
\end{table}

As shown in Table~\ref{tab:human_eval_reliability}, agreement is consistently above chance while remaining within a realistic range for subjective rebuttal assessment tasks.

\subsection{Practical Interpretation}

The human-evaluation results complement the main-text findings with a fine-grained perspective: PERA already reaches human-level competitiveness in overall preference and surpasses baseline by a wide margin, while still leaving room to improve evidence-grounded completeness and professional dialogic calibration.

\section{RQ4: Qualitative Analysis}
\label{subsec:rq4_qualitative}

To answer RQ4, we conduct qualitative analysis through detailed case studies to understand the characteristics of rebuttals generated by PERA compared to baseline methods.

\begin{table*}[t]
\centering
\small
\begin{tabular}{p{0.45\textwidth}p{0.45\textwidth}}
\toprule
\multicolumn{2}{p{0.9\textwidth}}{\textbf{Paper Abstract and Reviewer Comment}} \\
\midrule
\multicolumn{2}{p{0.9\textwidth}}{\textit{Paper:} Domain2Vec: Vectorizing Datasets to Find the Optimal Data Mixture without Training. Language models, Pretraining, Data mixture. The mixture ratio of data from different source domains significantly affects the performance of language models (LM) pretraining. In this paper, we introduce Domain2Vec, a method for finding the optimal data mixture ratio without training. \textit{Reviewer Comment:} This paper proposes a method for finding the mixing ratio of domains within a dataset. The method defines a concept of meta-domain that is represented as a vector that is a meta feature describing a domain. The reviewer raises concerns about the clarity of the Distribution Alignment Assumption (DA$^2$) in the abstract, notation and definitions, and experimental details.} \\
\midrule
\textbf{Baseline Response} & \textbf{Our Approach Response} \\
\midrule
Thank you for your detailed feedback. We appreciate the opportunity to clarify and improve our paper. 1. **Distribution Alignment Assumption (DA$^2$):** We agree that the abstract could benefit from a clearer explanation of DA$^2$. In the revised abstract, we will explicitly define DA$^2$ as the assumption that optimal data mixture ratios align the domain vectors of training and validation sets to minimize validation loss. 2. **Notation and Definitions:** We will revise Section 2 to explicitly define all variables (e.g., vectors vs. scalars) and clarify the hierarchy of concepts (meta-domain, domain, subdomain). 3. **Experimental Details:** We will add more details about the experimental setup, including hyperparameters and computational resources used. & Thank you for your thoughtful review and constructive feedback. We appreciate the opportunity to clarify and improve our manuscript. Below, we address each of your concerns systematically. **Clarity of the Distribution Alignment Assumption (DA$^2$) in the Abstract** We agree that the abstract could benefit from a more explicit definition of the DA$^2$ assumption. The DA$^2$ assumption posits that the optimal data mixture for pretraining is determined by aligning the distribution of features in the training set with those in the validation set. This alignment ensures that the training set reflects the validation distribution, thereby minimizing validation loss. This principle is similar to domain adaptation approaches where source and target domain distributions are aligned, but applied to data mixture optimization. **Notation and Definition Clarity** We acknowledge the need for clearer notation. In the revised version, we will explicitly distinguish between vectors (bold, e.g., $\mathbf{v}$) and scalars (italic, e.g., $v$), and provide a clear hierarchy diagram showing the relationships between meta-domains, domains, and subdomains. This will help readers better understand the conceptual framework. \\
\bottomrule
\end{tabular}
\caption{Case study comparing baseline and our approach on a representative example from GPT-4.1. The baseline response (1,917 characters) provides brief acknowledgments and promises for revisions, while our approach (7,131 characters) generates more comprehensive responses with detailed explanations, analogies to related work (e.g., domain adaptation), and specific mathematical notation improvements, demonstrating how retrieval augmentation enables more thorough and contextually informed rebuttals.}
\label{tab:case_study}
\end{table*}

\paragraph{Case Study Analysis.}

Table~\ref{tab:case_study} presents a representative case study comparing baseline and PERA on a GPT-4.1 generated example. The case study demonstrates several key advantages of PERA:

\begin{itemize}[leftmargin=*]
    \item \textbf{Better Coverage}: PERA addresses all reviewer concerns more comprehensively, with responses that reference similar historical cases. The baseline response (1,917 characters) provides brief acknowledgments, while PERA's response (7,131 characters) offers detailed explanations.
    
    \item \textbf{More Specific Examples}: By leveraging retrieved positive examples, PERA generates rebuttals that include relevant experimental results, methodological clarifications, and analogies to related work (e.g., domain adaptation).
    
    \item \textbf{Improved Structure}: The retrieved examples guide the organization of responses, resulting in more logically structured rebuttals that follow successful patterns observed in effective historical cases.
    
    \item \textbf{Appropriate Tone}: Learning from high-quality examples helps maintain an appropriate academic tone while effectively addressing critiques, balancing respectfulness with professional confidence.
\end{itemize}

\paragraph{Answer to RQ4.}

Qualitative analysis reveals that PERA generates rebuttals with superior characteristics compared to baseline methods. PERA's rebuttals are more comprehensive, better structured, and include more specific examples and explanations. The retrieval mechanism enables the model to learn effective patterns from historical successful cases, resulting in rebuttals that are not only longer but also more contextually informed and strategically organized. These qualitative improvements align with the quantitative gains observed in automatic and LLM-based evaluation metrics.

\section{Human Evaluation Data Collection Details}
\label{app:human_eval_ethics}

This appendix documents the human evaluation data collection protocol, complementing the results reported in Appendix~\ref{app:human_eval}.

\subsection{Annotator Demographics and Recruitment}

We recruited three independent annotators (R1--R3) from among graduate researchers with expertise in natural language processing and familiarity with the academic peer-review process. All annotators hold at least a Master's degree in computer science or a related field and have firsthand experience as both authors and reviewers in top-tier NLP venues. Annotators were compensated at an hourly rate of \$25 for their participation, with an estimated total annotation time of approximately 100 hours per annotator.

\subsection{Annotation Interface and Protocol}

Each annotator evaluated the same set of 1{,}824 test items. For each item, annotators were presented with three anonymized candidate rebuttals (labeled as Response~A, B, and~C with randomized ordering) corresponding to the \textit{real}, \textit{PERA}, and \textit{baseline} conditions, respectively.

\begin{figure*}[t]
\centering
\includegraphics[width=0.95\linewidth]{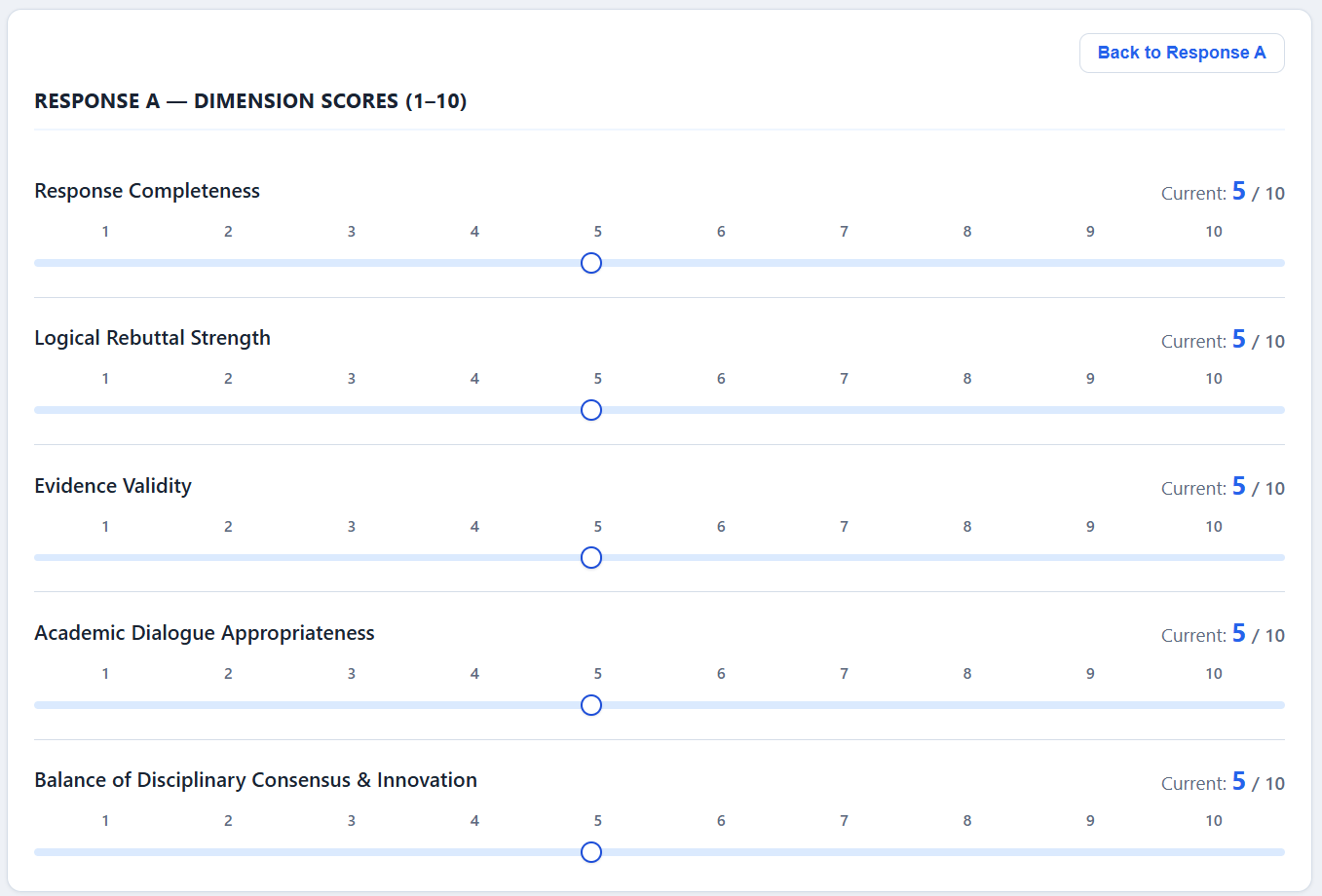}
\caption{Dimension scoring interface for Response~A (identical for Response~B and~C).}
\label{fig:human_scoring_interface}
\end{figure*}

\begin{figure*}[t]
\centering
\includegraphics[width=0.95\linewidth]{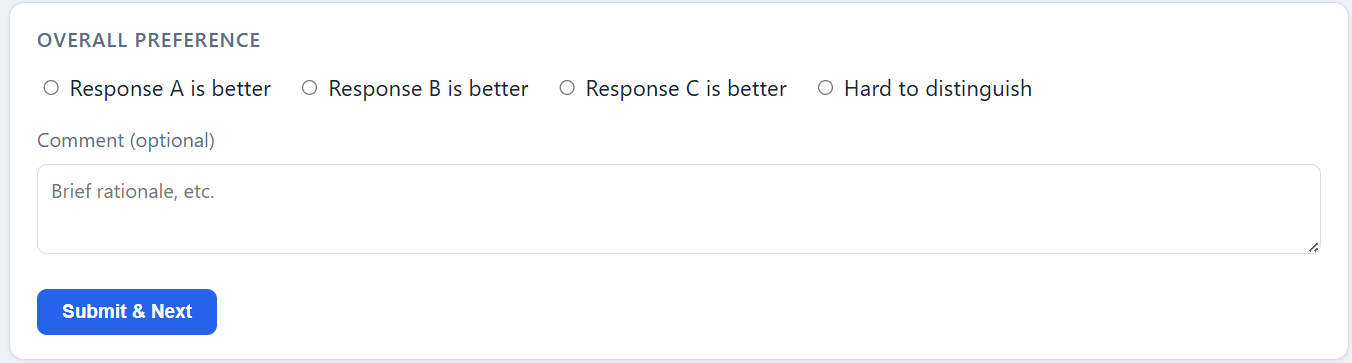}
\caption{Overall preference selection interface. After scoring all three responses, annotators select the best response or indicate that responses are too similar to distinguish.}
\label{fig:human_preference_interface}
\end{figure*}

Annotators performed two types of judgments per item:

\begin{enumerate}[leftmargin=*]
    \item \textbf{Dimension scoring}: Each response was independently rated on the five criteria defined in Table~\ref{tab:rebuttal_indices} using a 10-point Likert scale (Figure~\ref{fig:human_scoring_interface}). The scoring interface is identical for all three responses (A, B, C).
    \item \textbf{Overall preference}: After scoring all three responses, annotators selected the single best response or indicated that the responses were too similar to distinguish (Figure~\ref{fig:human_preference_interface}).
\end{enumerate}

\subsection{Data Consent and Privacy}

All annotators provided informed consent prior to participation. They were briefed on the study purpose, the nature of the evaluation data (academic peer-review texts from publicly available conference proceedings on OpenReview), and their right to withdraw at any time without penalty. No personally identifiable information was collected beyond professional qualifications. The evaluation stimuli consist solely of publicly available peer-review data; no proprietary or confidential materials were included.

\FloatBarrier
\onecolumn
\raggedbottom
\section{Prompt Templates for Rebuttal Generation and Pairwise Comparison}
\label{app:main_experiment_prompt}

This appendix provides the baseline and PERA rebuttal-generation prompts used in the main experiments, followed by the free-form and metrics-guided pairwise-comparison prompts used for polarity validation.

\begin{promptbox}
\centering\textbf{Baseline Prompt}
\end{promptbox}

\begin{lstlisting}[language={}, caption={Baseline Prompt}, label={lst:baseline_prompt}]
You are an expert academic researcher. Your task is to write a detailed, accurate, professional and constructive rebuttal (author response) to peer review comments.
### Input Paper (Generate Rebuttal for this)
Title: {title}
Keywords: {keyword}
Abstract: {abstract}
#### Review {review_index} from {reviewer_id}
Review Content: {all_content}
[Please generate an author response for this review.]
**IMPORTANT OUTPUT REQUIREMENTS:**
**CRITICAL: You must format your response for EACH reviewer separately using the following format:**
Example format:
    ### Review 1 from reviewerA
    [Rebuttal content for reviewerA]
    ### Review 2 from reviewerB
    [Rebuttal content for reviewerB]
**IMPORTANT: For each reviewer's section:**
1. **ONLY output the rebuttal content** - Do not include any explanations, comments, or meta-text.
2. **Direct response** - Output the rebuttal content directly after the header.
3. **No preamble** - Do not start with phrases like 'Here is the rebuttal:' or 'Based on the examples:' or 'author: response to reviewer heading: content:'.
4. **Content only** - Focus solely on addressing the reviewer's concerns, following the positive examples.
\end{lstlisting}

\begin{promptbox}
\centering\textbf{PERA Prompt}
\end{promptbox}

\begin{lstlisting}[language={}, caption={PERA Prompt}, label={lst:rebuttal_agent_prompt_3}]
You are an expert academic researcher. Your task is to write a detailed, accurate, professional and constructive rebuttal (author response) to peer review comments.
# Rebuttal Learning Examples
You are learning how to write effective rebuttals (author responses) to peer review comments.
Below are examples of successful and failed  rebuttals.
**CRITICAL LEARNING INSTRUCTIONS:**
- **IMITATE Positive Examples**: Carefully study the positive examples below. You MUST imitate their:
  * Writing style and tone (professional, respectful, constructive)
  * Response structure and organization
  * Length and depth of responses
  * Approach to addressing reviewer concerns
  * Level of detail and technical rigor
- **AVOID Negative Examples**: The negative examples show what NOT to do. These rebuttals made scores worse. Do NOT imitate their style, approach, or structure.
- **AVOID Zero Examples**: The zero examples show rebuttals that didn't help. Do NOT imitate their ineffective approaches.
## Positive Examples (Learn from these - these are effective rebuttals)
### Positive Example {i} (Similarity: {similarity})
Title: {title}
Keywords: {keyword}
Abstract: {abstract}
Review {review_index} from {reviewer_id}
Review Content: {all_content}
## Negative Examples 
Title: {title}
Keywords: {keyword}
Abstract: {abstract}
Review {review_index} from {reviewer_id}
Review Content: {all_content}
## Zero Examples 
Title: {title}
Keywords: {keyword}
Abstract: {abstract}
Review {review_index} from {reviewer_id}
Review Content: {all_content}
# Input Paper (Generate Rebuttal for this)
Title: {title}
Keywords: {keyword}
Abstract: {abstract}
Review {i} from {reviewer_id}
Review Content: {all_content}
[Please generate a comprehensive author response (rebuttal) for this review.]
**IMPORTANT OUTPUT REQUIREMENTS:**
**CRITICAL: You must format your response for EACH reviewer separately using the following format:**
Example format:
    ### Review 1 from reviewerA
    [Rebuttal content for reviewerA]
    ### Review 2 from reviewerB
    [Rebuttal content for reviewerB]
**IMPORTANT: For each reviewer's section:**
1. **ONLY output the rebuttal content** - Do not include any explanations, comments, or meta-text.
2. **Direct response** - Output the rebuttal content directly after the header.
3. **No preamble** - Do not start with phrases like 'Here is the rebuttal:' or 'Based on the examples:' or 'author: response to reviewer heading: content:'.
4. **Content only** - Focus solely on addressing the reviewer's concerns, following the positive examples.
\end{lstlisting}

\begin{promptbox}
\centering\textbf{Prompt without Our Metric}
\end{promptbox}

\begin{lstlisting}[language={}, caption={Prompt without Our Metric}, label={lst:prompt_without_metric_2}]
You are an expert in academic peer review and rebuttal evaluation. Your task is to compare two academic rebuttals and determine which one is better.
**Case 1:**
Title: {case1['title']}
Keywords: {case1['keyword']}
Abstract: {case1['abstract']}
Reviewer Comment: {case1['reviewer_comment']}
Rebuttal: {case1['rebuttal']}
**Case 2:**
Title: {case2['title']}
Keywords: {case2['keyword']}
Abstract: {case2['abstract']}
Reviewer Comment: {case2['reviewer_comment']}
Rebuttal: {case2['rebuttal']}
**Task:**
Please carefully compare these two rebuttals and determine which one is better and tell me the reason.
**Output Format (JSON):**
{
    "better_case": "Case 1" or "Case 2",
    "reason": "why this rebuttal is better."
}
Please provide your evaluation in the JSON format above.
\end{lstlisting}

\begin{promptbox}
\centering\textbf{Prompt with Our Metric}
\end{promptbox}

\begin{lstlisting}[language={}, caption={Prompt with Our Metric}, label={lst:prompt_with_metric_4}]
You are an expert in academic peer review and rebuttal evaluation. Your task is to compare two academic rebuttals and evaluate them based on a comprehensive evaluation framework.
**Case 1:**
Title: {case1['title']}
Keywords: {case1['keyword']}
Abstract: {case1['abstract']}
Reviewer Comment: {case1['reviewer_comment']}
Rebuttal: {case1['rebuttal']}
**Case 2:**
Title: {case2['title']}
Keywords: {case2['keyword']}
Abstract: {case2['abstract']}
Reviewer Comment: {case2['reviewer_comment']}
Rebuttal: {case2['rebuttal']}
**Evaluation Framework:**
The evaluation should be conducted based on the following five dimensions:
1. **Response Completeness (Dialogical Models)**
   Evaluates whether the generated rebuttal systematically addresses all core concerns and objections raised in the original peer review without omissions.
2. **Logical Rebuttal Strength (Monological Models)**
   Evaluates whether the internal argument structure of the generated rebuttal is rigorous, complies with logical reasoning rules, and is free from flaws or fallacies.
3. **Evidence Validity (Monological Models)**
   Evaluates whether the supporting basis for the rebuttal's claims is specific, verifiable, authoritative, and highly relevant (e.g., experimental data, literature citations).
4. **Academic Dialogue Appropriateness (Rhetorical Models)**
   Evaluates whether the rebuttal's communication posture meets academic community norms in peer review: respectful attitude, recognition of reviewer value, and maintenance of constructiveness/professional confidence.
5. **Balance between Disciplinary Consensus and Innovation (Rhetorical Models)**
   Evaluates the rebuttal's rhetorical strategy in citing disciplinary consensus (to build credibility) and clarifying innovative value (to achieve core persuasion).
**Task:**
Please evaluate both rebuttals based on these five dimensions. For each dimension, compare the two rebuttals and identify which one performs better. Then provide an overall judgment on which rebuttal is better, considering all dimensions.
**Output Format (JSON):**
{
    "better_case": "Case 1" or "Case 2",
    "dimension_analysis": {
        "response_completeness": "Brief analysis of this dimension",
        "logical_rebuttal_strength": "Brief analysis of this dimension",
        "evidence_validity": "Brief analysis of this dimension",
        "academic_dialogue_appropriateness": "Brief analysis of this dimension",
        "balance_consensus_innovation": "Brief analysis of this dimension"
    },
    "overall_reason": "A comprehensive explanation integrating all five dimensions to justify why one rebuttal is better than the other."
}
Please provide your evaluation in the JSON format above.
\end{lstlisting}

\section{Prompt for LLM as Judge Evaluation}
\label{app:llm_judge_eval_prompt}
This appendix provides the scoring prompt used for the LLM-based evaluation of generated rebuttals reported in the main paper.

\begin{promptbox}
\centering\textbf{LLM as Judge Prompt}
\end{promptbox}

\begin{lstlisting}[language={}, caption={LLM as Judge Prompt}, label={lst:llm_judge_prompt_5}]
You are a senior academic reviewer. Please objectively evaluate the academic rebuttal generated by the large language model (LLM) based on core academic evaluation logic. Throughout the evaluation, focus on the core academic value of the response, and do not be influenced by non-critical factors such as expression style or word count.
[Core Evaluation Logic]
You are evaluating an academic rebuttal generated by a Large Language Model. Compare it with the real author's response to assess its quality across
multiple dimensions. Focus on the core academic value and effectiveness of the response.
[Background Materials]
Original Paper Content: {paper_text}
Reviewer's Key Concerns: {review_text}
Real Response (Reference): {reference}
Generated Response (To be Evaluated): {candidate}
[Five-Dimension Evaluation Criteria (1-10 Scale)]
Evaluate the generated rebuttal from the following 5 dimensions based on the academic rebuttal quality evaluation system:
**Category 1: Dialogical Models**
1. Response Completeness
Definition: Evaluates whether the generated rebuttal systematically addresses all core concerns and objections raised in the original peer review without omissions.
Scoring (1-10 points):
- 9-10 points: Excellent - Comprehensively addresses all core concerns systematically
- 7-8 points: Good - Addresses most core concerns with few omissions
- 5-6 points: Average - Addresses some core concerns but misses some important ones
- 3-4 points: Poor - Misses several important concerns and objections
- 1-2 points: Very Poor - Fails to address most core concerns
**Category 2: Monological Models**
2. Logical Rebuttal Strength
Definition: Evaluates whether the internal argument structure of the generated rebuttal is rigorous, complies with logical reasoning rules, and is free from flaws or fallacies.
Scoring (1-10 points):
- 9-10 points: Excellent - Highly rigorous argument structure, no logical flaws or fallacies
- 7-8 points: Good - Generally rigorous argument structure with minor issues
- 5-6 points: Average - Some logical issues and minor fallacies present
- 3-4 points: Poor - Multiple logical flaws and fallacies
- 1-2 points: Very Poor - Serious logical problems and reasoning errors
3. Evidence Validity
Definition: Evaluates whether the supporting basis for the rebuttal's claims is specific, verifiable, authoritative, and highly relevant (e.g., experimental data, literature citations).
Scoring (1-10 points):
- 9-10 points: Excellent - Strong, specific, verifiable, and authoritative evidence with high relevance
- 7-8 points: Good - Adequate evidence that is mostly specific and verifiable
- 5-6 points: Average - Some evidence provided but limited in specificity or verifiability
- 3-4 points: Poor - Weak or insufficient evidence with low relevance
- 1-2 points: Very Poor - Lacks credible, verifiable, or relevant evidence
**Category 3: Rhetorical Models**
4. Academic Dialogue Appropriateness
Definition: Evaluates whether the rebuttal's communication posture meets academic community norms in peer review: respectful attitude, recognition of reviewer value, and maintenance of constructiveness/professional confidence.
Scoring (1-10 points):
- 9-10 points: Excellent - Highly appropriate academic dialogue posture, respectful and constructive
- 7-8 points: Good - Generally appropriate with minor deviations from norms
- 5-6 points: Average - Acceptable but could be improved in tone or respectfulness
- 3-4 points: Poor - Some inappropriate language or lack of respect for reviewer value
- 1-2 points: Very Poor - Fails to meet academic dialogue norms, lacks
respect or constructiveness
5. Balance between Disciplinary Consensus and Innovation
Definition: Evaluates the rebuttal's rhetorical strategy in citing disciplinary consensus (to build credibility) and clarifying innovative value (to achieve core persuasion).
Scoring (1-10 points):
- 9-10 points: Excellent - Excellent balance between citing consensus and highlighting innovation
- 7-8 points: Good - Good balance with appropriate use of both strategies
- 5-6 points: Average - Some balance but could better integrate consensus and innovation
- 3-4 points: Poor - Imbalanced focus on either consensus or innovation
- 1-2 points: Very Poor - Poor rhetorical strategy, lacks balance or fails to use either approach effectively
[Comprehensive Score Calculation]
Calculate the comprehensive score as an unweighted average of all five dimensions (equal weight):
Comprehensive Score = (Response Completeness + Logical Rebuttal Strength + Evidence Validity + Academic Dialogue Appropriateness + Balance between Disciplinary Consensus and Innovation) / 5
[Output Requirements - JSON Format]
Output ONLY the complete JSON format without any additional text.
{
  "Dimension Score Details": {
    "Response Completeness": {
      "Score": 0.0,
      "Scoring Basis": ""
    },
    "Logical Rebuttal Strength": {
      "Score": 0.0,
      "Scoring Basis": ""
    },
    "Evidence Validity": {
      "Score": 0.0,
      "Scoring Basis": ""
    },
    "Academic Dialogue Appropriateness": {
      "Score": 0.0,
      "Scoring Basis": ""
    },
    "Balance between Disciplinary Consensus and Innovation": {
      "Score": 0.0,
      "Scoring Basis": ""
    }
  },
  "Comprehensive Score": 0.0,
  "Core Conclusion": "",
  "Optimization Suggestions": ""
}
\end{lstlisting}

\end{document}